# Title: Physical Coding for Brownfield Laboratory Automation with Multi-Modal Agentic Mobile AI Robot

**Authors:**

Sung Yong Park,[1] Minyu Huang[1,2], Atharva Naik[1,3], Hayoun Lee[1,*]

**Affiliations:**

[1]AI-Reinforce MedTech Program, Department of Immunology and Immune Therapeutics, Keck School of Medicine, University of Southern California, Los Angeles, United States

[2]Department of Computer Science, Viterbi School of Engineering, University of Southern California, Los Angeles, United States

[3]Applied Data Science Program, Viterbi School of Engineering, University of Southern California, Los Angeles, United States

*Corresponding author. Email: hayoun@usc.edu

**Abstract:** How can we transform an existing scientific laboratory into an autonomous one without the need to replace all current equipment and restructure the physical space? Most established laboratories are “brownfield” environments, meaning they contain a variety of legacy devices designed for human use and face significant spatial constraints, which makes installing fully integrated automation expensive and difficult. To address these challenges, we developed “physical coding,” a novel three-layer framework (execution, tactical, and cognitive) that treats physical entities as control signals. Physical coding decomposes complex workflows into registered atomic tasks and enables system operation via natural language processing with Large Language Models (LLMs) and physical media like whiteboards. By mapping robot–environment interactions to software-interpretable functions and their outcomes to behavioral states, we built a “physical Application Programming Interface (API)” that enables programmable control of legacy devices. As a proof-of-concept, we developed the Multi-modal Agentic Unit for Next-generation brownfield laboratory Automation (MAUNA), a cognitive mobile robotic system using low-cost hardware and open-source software with local edge computing. MAUNA successfully performed three representative laboratory tasks across separate stations, guided by voice commands and handwritten instructions: (i) loading a microplate to a thermocycler, (ii) initiating via a button press, and (iii) retrieving a sample tube for vortexing before returning it to the rack. Our physical coding provides a practical, secure, and affordable pathway for transforming traditional laboratories into programmable, autonomous spaces without requiring extensive infrastructure modifications.

**One-Sentence Summary:** We created physical coding to integrate AI robot’s state judgment with physical action for brownfield laboratory automation.

# INTRODUCTION

Laboratory automation systems relieve researchers of repetitive experimental work, enabling sustained and consistent task execution that supports reproducibility and scientific discovery. (*1-3*). These systems vary from standalone automated instruments, which often result in fragmented islands of automation, to fully integrated self-driving laboratories that combine experimental planning, execution, and analysis within a closed feedback loop (*4-8*). While such integrated approaches mitigate fragmentation—especially in greenfield facilities (*9-11*) where equipment and workflows are custom-designed from the ground up (*12*)—most established life science and biomedical laboratories are typically “brownfield” environments. These legacy settings are characterized by heterogeneous equipment designed for human use, established protocols, and significant spatial constraints (*9-11, 13*). Consequently, deploying integrated automation in these environments often requires substantial investment and customization, a challenge further compounded by proprietary interfaces that hinder system integration. The central challenge, therefore, is to introduce affordable and flexible automation that does not require the fundamental restructuring of existing equipment, protocols, or physical spaces.

Our question is: “How do we transform an existing laboratory into an autonomous one?” This transformation favors an incremental integration strategy analogous to brownfield development in software engineering (*9-11*). Automation can initially support selected tasks and gradually assume broader coordination and execution functions while preserving useful equipment and established protocols. This provides a practical path toward greater autonomy without requiring comprehensive restructuring.

Open-source design and low cost are particularly important for this incremental approach. An open-source architecture supports modification and extension to accommodate site-specific instruments, interfaces, and workflows (*14, 15*). Low-cost components make it more feasible to introduce and expand automation within limited budgets while retaining functional equipment. Together, these characteristics can lower adoption barriers and support gradual integration across laboratories with varying infrastructure and technical resources.

Realizing brownfield automation requires both practical interfaces for incorporating equipment designed primarily for human operation and mechanisms for composing tasks across otherwise disconnected instruments into coordinated experimental workflows. A promising low-cost, open-source candidate is mobile ALOHA, a bimanual teleoperation system featuring robotic arms mounted on a mobile base (*16, 17*). This system can perform delicate manipulation tasks by learning directly from human demonstration using the Action-Chunking with Transformers (ACT) algorithm (*18*). Such imitation-learning-based robots can physically interact with legacy equipment that lacks Application Programming Interfaces (APIs).

However, building autonomous laboratories using mobile robots, even with advanced AI models, still presents several critical challenges. First, laboratory automation involves a wide range of tasks that cannot be effectively addressed by a single control approach. Instead, different tasks may require different methods, ranging from classical control (*19, 20*) to learning-based approaches, such as reinforcement learning (RL) (*21, 22*), imitation learning (IL) (*23-25*), and diffusion-based policies (*23, 26*). While these methods primarily address the execution of individual tasks, laboratory automation requires these tasks to be integrated, coordinated, and flexibly reconfigured into coherent experimental workflows. Therefore, a key challenge lies not merely in improving individual task performance, but in developing a unified framework that enables heterogeneous tasks to be seamlessly composed and executed. Second, there is a lack of effective state-transition mechanisms for coordinating tasks implemented using different control approaches and handling errors during their execution. In particular, the inability of a system to autonomously determine when a task has been completed can lead to logical gaps during transitions between tasks. Third, precision and reliability present additional challenges. Inaccuracies can arise within individual tasks and system components, as well as during their coordination and interaction. Even when each task is performed with reasonable precision, small task-level errors and interface-related deviations can propagate and accumulate throughout the workflow, reducing overall process accuracy. Finally, usability and adaptability pose further challenges. As the control architecture becomes increasingly complex, users must manage a growing amount of control logic, increasing the expertise required for system operation and complicating its deployment across diverse laboratory environments.

We emphasize a distinction between “automating an experiment” and “automating a laboratory.” The former focuses on executing a particular experiment; the latter aims to make the laboratory itself a programmable system that abstracts and unifies heterogeneous equipment and tasks. To this end, we propose “physical coding”, a novel three-layer framework that leverages physical entities as control signals. The low-level layer decomposes laboratory workflows—which often employ diverse control methods—into modular “atomic tasks”. The middle-level layer manages the execution flow by operationalizing these atomic tasks into action-based procedural programming. ACT acts as the core method for generating physical signals linked to the control flow. The high-level layer externalizes the control logic via Large Language Models (LLMs) and external media such as whiteboards, enabling users to operate the system using natural language. The hierarchical architecture of physical coding connects physical equipment, orchestrates workflows, and implements easy-to-use human interface.

As a proof-of-concept demonstration of physical coding, we developed MAUNA (Multi-modal Agentic Unit for Next-generation brownfield laboratory Automation) to efficiently connect fragmented islands of automation in a laboratory environment using low-cost hardware and open-source software. We demonstrate its capability by seamlessly executing three laboratory tasks, each at a separate station by taking multi-modal inputs via voice and handwritten whiteboard instruction.

## Physical coding

We created physical coding, a hierarchical framework that enables the execution of complex robotic tasks through modular task decomposition and physical control signaling. It moves beyond basic equipment manipulation and collectively addresses interrelated challenges in physical connectivity, state-transition control, and usability.

The low layer of physical coding (execution layer) focuses the modularization of complex operations into atomic tasks. This decomposition strategy is designed to address performance variations across robotic components and to extend support beyond classical control methods (*19, 20*) to cutting-edge learning-based approaches (*21-26*). At this layer, each behavioral state (e.g., a specific robot posture) is encoded as a concrete physical signal that provides a definitive trigger, ensuring that every atomic task terminates in an easily recognizable state. This state awareness enables the system to perceive physical and operational conditions—including those of legacy equipment without accessible APIs—while enabling atomic task reuse regardless of how it is implemented.

This middle-level layer of physical coding (tactical layer) organizes atomic tasks into an execution flow, defining their execution order and transition conditions between atomic tasks. The execution flow is represented as a procedural flowchart, where each node corresponds to an atomic task invocation and each edge defines a transition. This structure allows the workflow to proceed to the next atomic task, retry an atomic task, or invoke a corrective atomic task as needed. While a behavior tree (*27, 28*) may serve as an alternative, the central challenge is not the choice of workflow control method, but the ability to coordinate atomic tasks through state-aware branching. This is particularly important in brownfield laboratory environments, where existing instruments often lack accessible APIs or standardized interfaces for reporting their operational states. Using state information obtained through external sensing and task execution feedback, we can coordinate heterogeneous tasks and execute them conditionally within a unified workflow, regardless of their underlying control methods. Here we adopt the ACT to transform physical trajectories into deterministic control signals. We can train ACT with trajectories that terminate at the episode-ending signal poses that correspond to physical return values. For instance, a “pointing green” is mapped as success, while a “pointing red” as failure. Importantly, these signals can be used as state-aware branching of action-based procedural programming. Our approach is more efficient in real-time edge AI environments (*29, 30*) than more general-purpose methods, such as vision–language models (VLMs) (*31-35*), whose computational overhead can limit real-time performance.

At the high level (cognitive layer), physical coding provides a high-level abstraction that enables users to define control logic as task sequences displaced on physical objects, such as whiteboards. These sequences are orchestrated via a Large Language Model (LLM) (*36-38*) to create a functional workflow. This transition transforms the robot from a passive executor into a physical code interpreter, translating real-world textual information into real-time physical motion. Consequently, this creates an “environmental recursive loop” where the final command directs the robot to re-read the whiteboard, restarting the physically encoded task sequence without the need for an internal software loop. The loop can be terminated by physically erasing the repeat command (“read the whiteboard”) from the board. Using diverse input interfaces and externalizing control logic, our physical coding repurposes the physical environment as a dynamic programming medium.

# RESULTS

## MAUNA: testbed of physical coding

We built MAUNA (Fig. 1) to address the persistent challenge of fragmented islands of automation within modern laboratory environments. MAUNA’s control architecture consists of three synergistic layers that enable high-level cognitive orchestration. The execution layer encapsulates various robot control methods into discrete, goal-oriented atomic tasks. The next tactical layer defines specific tasks by workflows of atomic tasks (Fig. 2), ensuring robust execution with deterministic branching, error recovery, and verification loops. The final cognitive layer is a multi-modal agentic interface responsible for decomposing unstructured user commands. This layer comprises an input sublayer and an interpreter sublayer; the former supports speech-to-text (STT), optical character recognition (OCR) (*39-41*), and text inputs, while the latter uses prompt engineering to translate multi-modal inputs into a series of workflow IDs.

MAUNA builds upon the Mobile ALOHA robot (*16, 17*), integrating its three computational units through a multi-node ROS 2 architecture (*14, 42*) (Fig. 1A). First, the main control unit, an on-board laptop, is dedicated to execution and real-time responsiveness, supporting both AI-driven methods, such as ACT, and direct robot control. Second, the precision positioning unit, running on a Raspberry Pi, independently processes AprilTag (*43*) visual data to provide accurate real-time position feedback, reducing computational demands on the main control unit. This unit ensures highly accurate pose estimation by processing data from an extra camera we added (Logitech C922x HD Pro webcam). Third, the AI processing unit acts as a local intelligence hub, managing the cognitive layer through a local LLM (*36*) and multi-modal processing. MAUNA evolves from a simple script executor into an agentic unit capable of decomposing complex instructions into a sequence of workflows that are executed solely on local computing units.

## MAUNA’s workflows

We designed three specific tasks to demonstrate the ability to bridge fragmented automation islands within a laboratory (Fig. 1A). These tasks, distributed across three separate stations, comprise: (A) the pick-up and vortexing of tubes as an example of stand-alone manual sample preparation; (B) system status verification and initiation via a button press; and (C) the loading of a microplate into a thermocycler. We defined 12 atomic tasks that serve as the building blocks of our physical coding framework and form the workflows required for completion operations across the three stations (Fig. 2). Among these 12, four core atomic tasks—move to base, inspect loading, check device status, and inspect tube—were trained using ACT for state-aware branching. The other eight are dedicated to navigation, robotic arm control, and multimodal input processing.

As shown in Fig. 1 and Supplementary Movie S1, MAUNA first navigates from its base to a physical whiteboard to perceive the task instructions (Figs. 1B and 1C). The instructions shown in Fig. 1D represent the high-level abstraction on a physical object. Upon reading this handwritten “physical code,” MAUNA sequentially performed the operations across three stations: tube pick-up and vortexing (Fig. 1E), system status verification and initiation (Fig. 1F), and microplate loading into a thermocycler (Fig. 1G), before finally retuning to the base (Fig. 1H). These perception-triggered robot operations demonstrate that physical coding effectively integrates isolated automation modules into a unified, cohesive pipeline.

## Tag-based positioning and verification

By abstracting tag-based positioning into an atomic task via the ACT policy model, we implemented physical coding for safe recovery. This ensures the robot can return to the center of the laboratory—the designated base point—after finishing its tasks or encountering an error, a necessity for multiple-station operation. We collected episodes of the robot returning to this center point from various positions and orientations and trained the ACT model. In particular, the dataset was curated to ensure the robot always aligned itself with Tag0 upon arrival, thereby ensuring the trained model directs the robot toward Tag0.

However, running the ACT model for a predetermined amount of time may not guarantee a successful return to the base. To resolve this, we defined the recognition of Tag0 as the “Behavioral State” and implemented a real-time feedback loop to determine whether the task is complete. If Tag0 is not recognized (behavioral state = False), the model continues its return-to-base inference.

Upon successful detection, this task is concluded, proceeding to the subsequent step. Accordingly, we defined an atomic task as the combination of the trained model's finite-time inference and a subsequent verification process of reaching the target state (“move to base”, Fig. 2). This atomic task is executed within the MAUNA execution layer, which functions not merely a basic command executor, but as a high-level coordinator governing both policy models and precision control modules. In particular, this state-based branching structure contributes to the dynamic optimization of inference and execution timing for the ACT model. Unlike conventional conservative control strategies—which set fixed, extended execution windows to account for all possible scenarios, often resulting in unnecessary latency—our physical coding approach maximizes efficiency and robustness by proceeding to the next phase upon Tag0 recognition. As depicted in Fig. 2A, the return-to-base workflow transitions into a sequence of position-adjustment atomic tasks. These tasks refine the robot's position and orientation with high precision, thereby completing the return operation.

## Physical indicator-based verification and recovery for state-aware branching

Reliable coordination of heterogeneous laboratory tasks requires a verification mechanism to determine whether each action has achieved its intended outcome. Such verification is particularly challenging in brownfield laboratories, where legacy instruments often communicate operational states via human-readable interfaces rather than accessible APIs. External observations are therefore needed to assess both instrument states and the physical outcomes of robotic actions. For instance, after loading a plate into a legacy thermocycler, the robot can use its cameras to verify that the plate is correctly seated. The resulting observation determines whether the workflow proceeds to the next task or initiates corrective reloading. Such state-aware branching requires the translation of observations into conditional logic that governs transitions between modularly implemented atomic tasks. Conventionally, these conditions are evaluated using predefined rules applied to sensor values, often requiring substantial customization to adapt to varying condition. More recently, vision–language models (VLMs) have been explored to describe observed states in natural language and assess whether specified conditions are met (*31-35*). However, these approaches present a trade-off between flexibility and computational cost: large VLMs can impose computational demands that hinder real-time inference on local edge devices.

To overcome these limitations, our physical coding framework introduces a novel branching method that utilizes ACT that integrates state judgment with action. We train the system on multiple episodes of success and failure within a specific scenario, inducing the robotic arm to generate different poses based on the outcome of the judgment. This approach renders robot’s behavior flow intuitive, thereby increasing accessibility to non-expert users.

Applying this intuitive signaling to the high-precision requirements of microplate loading for a thermocycler, we developed a specialized training dataset using physical position values to define success or failure. In successful loading episodes, the robot arm was trained to point toward a “Green Indicator” (Success); conversely, in failed episodes, the arm was trained to point toward a “Red Indicator” (Failure). To mitigate model bias and optimize discriminative performance, a balanced 1:1 ratio of successful and unsuccessful data was used during training.

The robot arm’s final position, derived from this training process, is defined as behavioral state—a core element of our physical coding framework. The system uses the inferred physical position values (joint positions) as inputs for logical branching. If the arm reaches the green indicator, the system triggers the “success path”, transitioning immediately to the next execution: closing the thermocycler lid. Conversely, if the arm reaches the red indicator, the system initiates a “recovery path” to perform the atomic task of reloading the plate (“fix plate loading” in Figs. 2C and 2F). This architecture is highly efficient because it externalizes the AI's internal decision-making through physical action; by feeding this behavioral state back into the control loop, we create a unified self-diagnostic scheme that integrates state judgment with physical action.

Figure 3 illustrated the dynamic branching of physical coding. When the microplate is loaded correctly, the camera on the right arm verifies the successful placement (Fig. 3B), the arm indicates the green marker (Fig. 3C), and the robot subsequently closes the lid (Fig. 3D). In contrast, if the microplate is misplaced, the right-arm camera detects the errors (Fig. 2E), the arm indicates the red marker (Fig. 3F), and the left arm then reloads the plate (Fig. 3G). For the tube-placement verification task, the arm returned to its ready position when the tube was correctly seated in the rack; otherwise, it maintained its pose facing the rack and reported the error (Figs. 3H-3L). In the status-checking atomic task, the left arm returned to its ready position upon detecting a green light, completing the verification. Conversely, if the light is red, the arm maintains its current pose to indicate a failure. Following a failed verification, the arm returns to the base position to perform fine-alignment before retrying the button press (Figs. 3M-3R).

## Precise positioning of low-cost non-holonomic mobile robots

Our physical coding effectively mitigated intrinsic hardware limitations, most notably the localization inaccuracies inherent in low-cost mobile platforms like Mobile ALOHA (*16, 17*). In laboratory environments, poor positioning accuracy often leads to frequent failures in precision-critical manipulation (*44, 45*). To address this, we decoupled precise positioning from task execution. Using a deterministic branching based on behavioral state verification, the system ensures that the task execution phase begins only after positioning has been verified. This approach effectively compensates for physical hardware constraints through software-level procedural logic.

We combined AprilTag-based visual feedback (*43*) with an iterative convergence approach. Recognizing that stochastic movement errors can be attenuated through continuous refinement, we implemented an iterative error-correction algorithm designed to minimize the residual error between the target and current positions.

Motion-related workflows were divided into two types of atomic tasks: mobile base movement and robot arm motion (Fig. 2F). Given the kinematic constraints of the differential-drive system (*46*), which lacks the ability to move laterally, a specific alignment sequence is required to prevent the accumulation of positioning errors. The mobile base alignment is divided into three atomic tasks executed in a precise order: y-axis translation (by zig-zag motion), followed by x-axis translation, and concluding with yaw rotation (Figs. 2A and 2B). Our sequential approach allows each degree of freedom to be corrected while minimizing the disturbance to previously aligned axes. Once the mobile base is precisely positioned, the system proceeds to the robot arm's motion. This structured decomposition ensures that the arm begins its operation from a pre-defined position at each station, thereby substantially increasing the reliability of the manipulation task.

To measure the motion accuracy of MAUNA, we designed a cyclic navigation routine between the base and station-C that incorporated three mobile base control methods: internal odometry control, AprilTag-based coarse alignment, and AprilTag-based fine alignment (Fig. 4A). This design allowed the positioning accuracy of all three methods to be evaluated within each cycle. The routine was repeated 20 times, with AprilTags used to measure the positioning outcome of each movement (*43*). Each cycle began at a designated position with the mobile base precisely aligned toward Tag0. Since station C is on the opposite side of Tag0, MAUNA rotated 180° using internal odometry (I in Fig. 4A). Subsequently, the robot moved toward the station using AprilTag-based feedback (II), followed by a fine alignment to ensure the precision required for loading the plate (III). To return to the base, the robot safely moved away from the station, rotated and repositioned itself where Tag0 was visible using the ACT-based atomic task described above (IV). Because the ACT policy model was trained using internal odometry, these movements were determined autonomously by the trained model. We can anticipate consistent inference outputs across ACT trials because fine alignment at station C established nearly identical initial conditions for each ACT trial. The robot then returned to the base via AprilTag feedback (V), and finally, it performed a fine alignment toward the designated position (VI). The results of the cyclic navigation tests are presented in Figs. 4B and 4C.

After the first 180° rotation (I), there were substantial deviations in both yaw and y-axis distance from the station-C AprilTag, when the system relied on internal odometry only (Fig. 4B). We observed a strong correlation between the yaw and y-axis distance ($R^2 = 0.86$), which allowed us to estimate y-axis distance value at a yaw of 0° (Fig. 4D). By correcting the y-axis distance to the value equivalent to a zero-degree yaw, we achieved significantly better convergence compared to the raw data (Fig. 4E). Nevertheless, the variance along the y-axis remained approximately seven times greater than that of the x-axis (Fig. 4E). This observation can be interpreted by “physical lateral drift” that may occur during in-place rotations in differential-drive mobile robots.

After correcting the raw data for yaw effects, we plotted MAUNA’s positions after each sequence step (I-VI) relative to the Tag0 reference point (Fig. 4B). As shown in Fig. 4C, movements relying on internal odometry exhibit high errors (I and IV). The fine alignment performed in steps III and VI demonstrated that these errors can be reduced considerably. For step III, the standard deviations in the y and x distances from the 20 trials were measured to be 3.8 mm and 1.1 mm, respectively. Here, the larger standard deviation in the y-axis is due to the sequential nature of the alignment process: since y-axis alignment was performed first, the subsequent x-axis alignment introduced unintended errors into the y-direction.

## Workflow accuracy and error correction rate of MAUNA

Mauna achieved a 95% success rate across 20 trials in loading the microplate into the thermocycler and closing the lid at station C (Fig. 5A and Supplementary Movie S2). Nineteen of these trials were successful on the first attempt, while one case failed to load the plate across three attempts using physical coding’s error recovery atomic task (“fix plate loading”, Figs. 2C and 2F).

To evaluate the error correction rate of plate position fixation independently, the plate was intentionally misaligned within the thermocycler for 20 trials (Supplementary Movie S3). Mauna successfully picked up and re-loaded the plate in 18 instances, demonstrating a 90% success rate in correcting the plate position (Fig. 5A).

At station A, MAUNA successfully completed the task of system status verification and subsequent initiation via button press in all 20 trials, achieving a 100% success rate (Fig. 2D and Fig. 5B). Of these, 17 trials were successful on the first attempt (Fig. 5B and Supplementary Movie S4). In two instances, initial button-press attempts failed due to an erroneous open state of the gripper (Fig. 3P). However, the task was successfully completed upon a second attempt following gripper closure and re-alignment. In one remaining instance, Mauna initially pressed the edge of the button, which failed to change the indicator light to green. The task was then completed on the second attempt after re-alignment, following the workflow shown in Fig. 2D.

The station B workflow (Fig. 2E)—picking up a tube, vortexing, and returning it to the rack—had a 90% success rate across 20 trials (Fig. 5C and Supplementary Movie S5). The two failures occurred during the final step of returning the tube to the rack, as the vortexing process altered the angle of the tube within the gripper (Supplementary Movie S6).

## Multi-modal input and task decomposition

The cognitive layer of MAUNA is implemented as a multimodal agentic interface that interprets user intent expressed in natural language and converts them into an executable sequence of workflow IDs (Supplementary Table S1). For example, when a user commands the robot to “read the whiteboard,” MAUNA navigates from its base to the whiteboard to retrieve the instructions. These instructions, read from a physical object, are then converted into a sequence of workflow IDs. Each ID maps to an executable flowchart, which is further decomposed into atomic tasks via procedural programming. These atomic tasks are modularized to integrate both traditional control methods and state-of-the-art learning-based approaches. The state of each module is represented as a behavioral state (e.g., specific robot poses), which can be effectively implemented using ACT.

MAUNA is capable of processing various inputs, including text, voice, and handwriting on a whiteboard (Fig. 6). It unifies all inputs into a text-based format via a Speech-To-Text (STT) sub-layer for voice commands and an Optical Character Recognition (OCR) sub-layer for handwritten text. The converted text is then analyzed through prompt engineering using an open-source LLM embedded in the AI processing unit (Fig. 1A). To validate the robustness of this multilingual processing, we conducted tests using Gemini to translate and generate a diverse set of command variations across 65 natural languages; the results demonstrated that gemma4:31b (*47*) consistently mapped these various linguistic inputs to the correct label sequences without any errors (Supplementary Tables S2-S6). Furthermore, by using system prompts written in English, we ensured that the final output remained a precise and deterministic sequence of predefined workflow IDs, regardless of the input language and without the need for an intermediate translation step.

Mauna’s overall operation consists of a sequence of the predefined workflow IDs. For example, when a voice command such as “Check the whiteboard” is issued via the AI processing unit (Fig. 1A), the STT sub-layer converts this voice command into text, which the LLM then translates into a label sequence, such as **i** (Initialize) → **e** (Go to whiteboard and check the schedule). Each label is then executed sequentially by the tactical layer (Figs. 1B and C). During this process, a snapshot of the whiteboard is captured (Fig. 1D) and converted into text by the OCR sub-layer. While errors may occur during the OCR process (see Supplementary Materials), these are effectively filtered out by the LLM through prompt engineering during the conversion phase. Once the LLM maps the user's natural language command to an optimal label sequence (e.g., **i** → **f** → **d** → **a**→ **b** → **g** → **h** → **c**), MAUNA executes them in order (Figs. 1E-1H). This high-level physical coding constitutes “environmental recursion”, in which the physical environment itself serves as dynamic source code. For instance, if the final command written on the whiteboard is to 'check the whiteboard,' the robot will recursively repeat the instructions on the board until that command is physically erased. Consequently, the robot can be programmed and controlled simply by altering the physical environment, such as by writing new instructions on a whiteboard.

Our AI processing unit was physically decoupled from the main control unit to isolate the computationally intensive LLM inference, thereby mitigating any potential interference with the robot's real-time control stability. Consequently, MAUNA demonstrated its efficacy as an agentic unit capable of autonomously executing complex laboratory workflows through a hierarchical synergy of multimodal input, LLM-based task decomposition, and physical execution (Fig. 1 and Supplementary Movie S1).

## DISCUSSION

Open-source design and low cost are particularly important for this incremental approach. An open-source architecture supports modification and extension to accommodate site-specific instruments, interfaces, and workflows (*14, 15*). Low-cost components make it more feasible to introduce and expand automation within limited budgets while retaining functional equipment. Together, these characteristics can lower adoption barriers and support gradual integration across laboratories with varying infrastructure and technical resources.

In brownfield laboratory automation, open-source design and low cost are crucial for progressively integrating existing equipment into coordinated workflows. Unlike greenfield facilities, established life science and biomedical laboratories must accommodate heterogeneous instruments, site-specific spatial layouts, and evolving experimental protocols. An open-source architecture facilitates the adaptation of interfaces and control logic to diverse instruments and changing experimental requirements, while low-cost components support staged deployment within constrained budgets. Together, these characteristics provide a flexible and affordable path from isolated task automation toward integrated laboratory workflows, reducing the need for extensive infrastructure modifications and equipment while minimizing disruption to ongoing research.

We present MAUNA as a proof-of-concept for brownfield laboratory automation using open-source programs and affordable mobile AI robot hardware. The modular architecture enables a transition from rigid workflow execution to dynamically orchestrated, state-aware laboratory automation through the simple reconfiguration of pre-developed atomic tasks. The proposed framework is extensible beyond task-level state transitions to support more sophisticated system-level orchestration. For example, events such as low battery levels require not merely transitions between predefined tasks but the ability to handle system-level interruptions during workflow execution. This capability could be achieved by extending the orchestration layer with a supervisory mechanism that continuously monitors the overall system state and controls workflow execution. While predefined workflows specify what tasks should be performed and in what sequence, the supervisor would determine whether, when, and under what conditions these workflows should continue, pause, or be modified. Such an extension could enable reactive workflow execution and exception handling while preserving the modular architecture of the framework. Furthermore, integrating a human-in-the-loop notification system would allow the framework to alert users when unexpected situations arise that cannot be resolved through predefined recovery procedures, enabling human intervention while maintaining oversight and control over laboratory operations.

To evaluate the reliability of this dynamic branching and error-correction, we conducted 20 independent trials of microplate reloading. Among 20 induced misloading instances, all were successfully identified as errors, with 90% subsequently corrected. These results indicate that ACT-based verification is highly accurate and that the physical coding framework serves as an effective mechanism for error recovery.

Self-driving laboratories (SDLs) are closed-loop research platforms that integrate machine-learning-guided experiment selection with automated equipment, robotics, and real-time characterization (*4-8*). This integrated architecture is expected to enable the efficient exploration of vast, high-dimensional experimental conditions and connect previously separated stages—including reagent preparation, synthesis, purification, characterization, and performance evaluation—into a continuous workflow, thereby improving the pace, reproducibility, and resource efficiency of research. However, current SDL implementations largely follow a greenfield approach, in which equipment, spatial layouts, software, and experimental procedures are designed from the ground up for specific research objectives (*4-8*). Although this approach enables a high degree of automation optimized for targeted projects, it often results in expensive, customized platforms and limits their scalability and reconfigurability across different experiments and environments. These limitations become even more pronounced when SDLs are introduced into brownfield settings, where laboratory equipment and workflows are already in operation. In existing laboratories, vendor-specific equipment interfaces and communication protocols, fixed spatial layouts, legacy instruments not designed for automation or digital connectivity, and heterogeneous data formats complicate system integration, requiring substantial time and cost for deployment, reconfiguration, and troubleshooting. Such environments also make reliable sample transfer, the integration of real-time analytical instruments, and the standardization of experimental data more difficult. Therefore, the broad deployment of SDLs in existing laboratories will require modular hardware, device-agnostic control architectures, standardized communication and data interfaces, and reconfigurable robotic systems capable of adapting to changes in tasks and workspace layouts (*4-8*).

This study proposes the physical coding framework specifically designed to address the challenges associated with brownfield laboratory automation. This three-level hierarchical framework consists of (i) atomic tasks, (ii) procedural programming with action-based branching, and (iii) an LLM-mediated natural language interface to control a mobile AI robot in a brownfield environment. From a software-engineering perspective, our framework organizes low-level, hardware-specific control operations into a hierarchy of reusable software abstractions. This layered architecture allows high-level laboratory tasks to be defined and reconfigured without modifying the underlying hardware-control code.

Despite rapid advances in physical AI (*48, 49*), translating these capabilities into cost-effective laboratory automation remains challenging, particularly in resource-constrained and brownfield laboratories, because conventional solutions often require expensive proprietary hardware, extensive system customization, and specialized expertise in robotic integration and control (*13*). To address these barriers, we developed a physical coding framework built on open-source software and low-cost Commercial Off-The-Shelf (COTS) components. The use of readily available hardware improves affordability and replicability, while the modular control architecture supports adaptation across different instruments, tasks, and workspace configurations. Importantly, the framework decouples task logic from the source of manipulation commands, allowing autonomous control to be replaced or complemented by human input without restructuring the overall experimental workflow. This architectural flexibility provides a direct path toward teleoperation and, more broadly, shared autonomy, in which AI executes routine and repeatable operations while human operators intervene in tasks requiring fine manipulation, contextual judgment, or recovery from unexpected events. Collectively, these capabilities position the physical coding as an accessible and adaptable bridge between advanced robotic control and researchers’ experimental intent, thereby lowering the technical and financial barriers to laboratory automation.

To represent the fragmented islands of automation commonly encountered in brownfield laboratories, we constructed a mock-up testbed comprising three representative scenarios in which otherwise automated workflows still require human intervention: (i) loading a microplate to a thermocycler, and manually closing the lid; (ii) monitoring a simulated equipment-status display and operating a control button when required; and (iii) picking up and vortexing a centrifuge tube, a routine operation in sample preparation. Our results demonstrate that AI mobile robots can maintain process continuity by physically bridging disconnected instruments, allowing laboratories to leverage their existing infrastructure rather than replace it with new automation hardware.

The primary challenge in connecting these fragmented islands via mobile robots is ensuring efficient and precise transitions between stations. After completing a task at one station, the robot must safely withdraw before navigating to the next destination. In particular, successful task execution depends critically on the mobile base’s ability to reach its target pose with sufficient accuracy. During ACT-based training of mobile ALOHA for a mobile pick-and-place task requiring the robot to approach a target object, grasp it, and place it into a designated container, even minor errors in mobile-base positioning caused misalignment between the robotic arm and the target object, resulting in grasp failure. To address this, we implemented a visual calibration method by adding a front-facing webcam and attaching AprilTags to each station. Our approach achieved stable mobile-base positioning with the desired accuracy.

Grounded in the principle of separation of concerns, our approach delineates functional responsibilities among participants, enabling them to operate independently within their respective domains while maintaining effective coordination throughout the laboratory workflow. Robot experts concentrate on the definition and optimization of atomic tasks; intermediate managers implement automation workflows via procedural programming according to specific station requirements; and end-users can orchestrate the entire experiment using natural language without needing to engage in software engineering. The LLM-mediated mapping of natural language instructions to pre-defined tasks allows end-users to command laboratory procedures using only natural language. Consequently, this provides a modular ecosystem in which experts at each stage can participate independently in development and operation. In particular, the method of “environmental recursion”, which conveys user intent through physical media such as whiteboards, completely isolates the system's internal implementation details from the user. This allows end-users to interact with the robot intuitively without the need to learn complex APIs or programming languages. Furthermore, the explicit boundaries among hierarchical layers enforce separation of concerns, allowing each layer to be developed or modified independently through well-defined interfaces. This modularity makes the lower and intermediate layers particularly amenable to vibe coding, as it necessitates only layer-specific requirements and interface definitions, without access to the complete system codebase.

From a practical standpoint, our physical coding—driven by action-based branching via ACT—presents an optimal balance between Vision-Language Models (VLM) (*31-35*) and simple recognition models such as Vision Transformers (ViT) (*50*); the former suffers from excessive computational costs, while the latter lacks behavioral connectivity. Using lightweight, ACT-based policy models optimized for specific tasks, the system ensures real-time responsiveness, prevents

VLM hallucinations (Supplementary Table S7) (*31-35*) to guarantee deterministic execution, and improves learning efficiency (Supplementary Fig. S1). Notably, this approach is advantageous for brownfield laboratory automation, as it facilitates the integration of legacy equipment that lacks a native API. By representing robot–environment interactions as software-interpretable functions (atomic tasks) and their outcomes as behavioral states, we can construct a “physical API” that enables programmable control of legacy devices. This bridges the gap between manual hardware and digital control without necessitating expensive hardware modifications.

The integration of LLMs for natural language processing enables multilingual support and provides inherent robustness, allowing the system to recover from recognition errors associated with OCR or STT processing. By integrating OCR, STT, and LLM capabilities as independent open-source modules that are invoked only when needed, our system reduces unnecessary computational overhead and supports efficient operation on low-cost hardware. Furthermore, the use of open-source software and local LLMs enables the system to operate independently of external services. Although local inference may introduce some latency, it eliminates dependence on internet connectivity and cloud-based platforms, thereby providing a secure and self-contained operating environment.

Our action-based branching uses its behavioral states for dual-purpose signaling; they function as logical signals for machine-to-machine (M2M) communication and as visual cues for the human operator (M2H). This zero-overhead visibility allows the operator to determine task status directly from the robot’s physical pose without relying on external display devices, thereby reducing cognitive load and improving system reliability. Our demonstration highlights the potential of commercial off-the-shelf (COTS) components to support diverse hardware configurations and application scenarios, while offering a straightforward approach to error handling in heterogeneous robotic systems.

Our testbed system, MAUNA, supports teleoperation, as does mobile ALOHA. This capability provides toward shared autonomy, in which AI robotic system autonomously performs repetitive tasks while human operators intervene in operations requiring high-precision manipulation. The system thus serves as an effective bridge between advanced robotic control and the specific experimental objectives of individual researchers. In terms of training efficiency, pretrained diffusion policies (*51*) can enable atomic tasks to be learned from only few-shot demonstrations. Here, hybrid training strategy may therefore be advantageous, with station-to-station transfer motions handled separately from manipulation behaviors learned from direct teleoperation demonstrations.

A key challenge in using mobile robots to bridge these fragmented islands is ensuring efficient and precise transitions between stations. After completing a task at one station, the robot must safely withdraw before navigating to the next destination. In particular, successful task execution depends critically on the mobile base’s ability to reach and accurately align with the target pose.

While physical coding is not inherently tied to a specific robotic platform, our current evaluation was constrained by the testbed’s hardware. Consequently, MAUNA’s reported accuracies of 90% to 100% represent a conservative estimate, as they do not account for potential performance gains from more advanced sensing, computation, or actuation. Further evaluations across diverse robotic configurations are required to fully establish the broader applicability of physical coding. One specific limitation of the current testbed is its task-specific gripper design. We modified one gripper to reliably handle microplates, however, this specialization can potentially reduce their suitability for coordinated dual-arm manipulation in more complex tasks. This represents a trade-off between the reliable execution of the target workflow and general-purpose manipulation capability. Future work will address this by using interchangeable or more versatile end-effectors and improving dual-arm coordination.

The mock experimental scenarios employed only relatively simple arm motions, including the playback of prerecorded trajectories and precise movements specified through robot-arm coordinates. This design was intentional, as the experiments aimed to demonstrate that the target tasks could be accomplished primarily through precise positioning of the mobile base without requiring sophisticated manipulation policies. Nevertheless, the current evaluation does not demonstrate the system’s ability to perform more complex manipulation tasks. Incorporating learning-based control could extend the framework to tasks requiring adaptive, coordinated, or less structured arm motions. Additionally, the mobile base achieved sufficient positioning accuracy through iterative AprilTag-based pose correction. Although this approach was adequate for the tasks considered in this study, its repeated correction process may limit control speed. Faster and more continuous localization and control could be investigated using (i) LiDAR-based localization Automated guided vehicle systems, state-of-the-art control algorithms and T techniques (*44*) or (ii) sensor fusion combining camera observations, LiDAR measurements and wheel odometry (*44*). In addition, an RGB-D camera could support precise distance estimation and relative pose adjustment during the final approach to laboratory equipment. Finally, the experiments were conducted in a controlled environment and did not address human intervention or unexpected obstacles. Future work should therefore incorporate dynamic obstacle detection and avoidance, as well as failure detection and recovery mechanisms, to support reliable operation in less structured environments.

The mock laboratory was designed with an open central area to simplify the spatial configuration and facilitate mobile base navigation. This layout was intentionally adopted to isolate MAUNA’s core functionality from the complexities associated with navigating constrained spaces. However, this setup does not fully capture the diversity of real-world laboratory environments. For example, U-shaped workspaces, narrow passages, and confined areas may require more advanced path planning, orientation control, collision avoidance, and docking maneuvers. Therefore, MAUNA’s navigation performance and robustness in conventional, spatially constrained laboratory layouts remain to be evaluated.

The three-layer architecture of physical coding provides a robust framework for developing safer agentic AI. By decoupling low-level execution from the LLM within the cognitive layer, the system ensures that only tasks with predefined boundaries can be executed via the tactical layer’s parsing and orchestration. Specifically, the tactical layer serves as a critical intermediary, minimizing the inherent risks associated with a direct connection between the cognitive and execution layers. Consequently, by restricting the agent to a set of registered, certified atomic tasks, the system achieves a level of determinism that ensures operational safety.

# MATERIALS AND METHODS

## MAUNA system architecture

Building upon the Mobile ALOHA platform (Trossen Robotics)—which features dual robotic arms, a mobile base, and three RealSense D503 cameras for multi-angle perception—we developed MAUNA (Multi-modal Agentic Unit for Next-generation brownfield laboratory Automation). The control architecture of MAUNA is structured into three synergistic layers: the cognitive, tactical, and execution layers.

First, the cognitive layer functions as the high-level agentic interface, comprising the input sublayer and the interpreter sublayer. The input sublayer converts raw multi-modal data into text using the NVIDIA NeMo Canary-1B model for speech-to-text (STT) (*52*) and docTR (*41*) for OCR. The interpreter sublayer utilizes a prompt-optimized, open-weight Large Language Model (LLM), gemma4:31b (*47*), to parse unstructured natural language user commands. By referencing a predefined workflow list, the LLM determined the specific set and sequence of workflows required to complete the user’s request, outputting as a series of workflow IDs.

Second, the tactical layer serves as the intermediary that parses the series of workflow IDs received from the cognitive layer into executable flowcharts. This layer manages library of flowcharts developed through procedural programming, where each flowchart consists of a combination of multiple atomic tasks (Fig. 2). Through physical coding, this layer ensures operational robustness through deterministic branching and the implementation of error-recovery and verification loops.

Finally, the execution layer performs the atomic tasks within the flowcharts invoked by the tactical layer. Within this layer, ACT is used not only for motion execution but also to generate behavioral states based on execution outcomes, providing the structured feedback necessary for the tactical layer's decision-making. All three custom layers were implemented using Python and shell scripts.

## Distributed Computing and Hardware Implementation

MAUNA’s layered architecture is supported by a distributed computing system integrated via a multi-node ROS 2 framework (*14, 42*). The computational workload is partitioned across three specialized units to ensure system stability and real-time performance. Specifically, the execution layer is hosted on an on-board System76 laptop equipped with an NVIDIA RTX 4060 GPU (8GB), which handles direct robot control and the execution of learning-based models, such as ACT. This Main Control Unit (Fig. 1A) is supplied by the robot's primary battery.

A dedicated perception node—consisting of a Raspberry Pi and a Logitech C922x HD Pro webcam—was implemented to maintain high-fidelity spatial awareness without overloading the main controller. Designated as the Precision Positioning Unit (Fig. 1A), this note processes AprilTag data to provide real-time position feedback. The cognitive layer is driven by MAUNA’s AI Processing Unit (Fig. 1A), a centralized workstation with an NVIDIA RTX 4060 Ti GPU (16GB). Hosting the LLM, STT, and TTS locally within this intelligence unit minimizes latency for complex agentic workflows and eliminates reliance on cloud-based infrastructure, ensuring total operational autonomy. System-wide synchronization across these heterogeneous nodes is managed via ROS 2 (*14, 42*), with high-bandwidth communication facilitated by a TP-Link BE6500 WiFi 7 router to minimize bottlenecks in real-time visual data and control command transmission.

## Mobile base positioning and calibration

To address localization errors common in low-cost non-holonomic platforms like Mobile ALOHA (*16, 17*), we decoupled precise positioning from task execution via software-level procedural logic. Using a deterministic branching logic (system), MAUNA verifies its behavioral state and ensures task execution commences only after a predefined positional threshold is met.

Precise positioning was achieved via visual feedback using AprilTags (tag36h11 family, 16 cm × 16 cm). To reduce measurement noise and jitter inherent in single-frame visual detection, we computed average pose over multiple consecutive frames to obtain a stable estimate of its current position. Specifically, we employed a window of 10 frames for real-time mobile base control to balance stability and responsiveness, whereas 1,000 frames were averaged to report the final position to maximize estimation precision. An iterative convergence error-correction algorithm then minimized the residual error between the estimated and target poses, enabling high-accuracy positioning despite the stochastic errors inherent in low-cost hardware.

To account for the kinematic constraints of the differential-drive system—particularly its inability to move laterally—we adopted a sequential alignment protocol to minimize the accumulation of positioning errors. The mobile base alignment is executed in three-steps: (i) y-axis translation via zig-zag motion, (ii) x-axis translation, and (iii) yaw rotation. This decomposition allows for the independent correction of each degree of freedom, limiting disturbances to previously aligned axes and establishing a stable and reliable initial pose for subsequent robotic-arm manipulation.

## ACT-based conditional branching

For dynamic branching control, the ACT model was trained on 10 episodes from the microplate loading scenario, maintaining a balanced 1:1 ratio of successful (correctly loaded) and failed (misplaced) cases. The model was trained to produce two pointing actions, directing the arm toward a “green indicator” upon successful loading and a “red indicator” upon failure (Figs. 3A-G). Using ACT++ package (https://github.com/MarkFzp/act-plus-plus), we trained the model for 4,000 epochs with a learning rate of $1 \times 10^{-5}$, a batch size of 4, and a hidden dimension of 512, and selected the checkpoint with the best validation performance. The feed-forward network dimension was set to 3,200, with a chunk size of 100 and a KL divergence weight of 10. A fixed random seed of 1234 was used to ensure reproducibility. All training was performed on an NVIDIA GeForce RTX 4060 Laptop GPU. Upon successful completion of training, if the arm reaches the green indicator, the system triggers a success path (e.g., closing the thermocycler lid); otherwise, it initiates a recovery path (e.g., reloading the plate). Similarly, we applied the same training procedure to two additional atomic tasks (checking the device status and tube-placement verification).

## ACT-based base return

To ensure a safe return to the base from various locations, including multiple workstations, the ACT model was trained on diverse recovery trajectories, enabling it to select the optimal return path. The model was trained using 20 episodes in which the robot returned to the base from various initial positions and orientations. Each episode ended with the robot aligning itself with a designated visual marker, Tag0, upon reaching the base.

Because the time required to return to the base varied depending on the robot’s initial pose, inference was performed in short intervals. After each interval, the robot’s alignment with Tag0 was evaluated to determine whether inference should continue or terminate. This approach enables the creation of atomic tasks with clearly defined behavioral states or termination conditions. If Tag0 is not detected, the ACT model continues its inference; once Tag0 is recognized, the atomic task is concluded, and the system immediately proceeds to the subsequent atomic tasks. The ACT training conditions were the same as those described above.

## High-fidelity voice control interface

To enable intuitive human-robot interaction, we implemented a robust voice interface as the primary input layer for the agentic task orchestrator. Speech-to-Text (STT) conversion was performed using the NVIDIA NeMo Canary-1B model (*52*). Audio signals were captured in a single channel at 16 kHz and processed via a 5-second sliding window to ensure real-time responsiveness. A keyword-triggered mechanism was employed, utilizing "MAUNA" as the wake-word to initiate recording and "OVER" as the stop-word to terminate the session.

For real-time operational transparency, the Chatterbox Text-to-Speech (TTS) system (chatterbox-tts:2.1-gpu) was used to provide auditory feedback on system states (e.g., “Input Started,” “Processing,” and “Task Completed”) (*53*). To provide clear and consistent spoken feedback, we used reference-based voice synthesis with pre-recorded audio samples to maintain a professional vocal identity. This bidirectional voice interface allows operators to monitor system status through auditory cues, reducing the need for continuous visual supervision and improving overall operational efficiency.

## Multimodal instruction acquisition and LLM-based user command processing

To enable flexible human-robot interaction, we implemented a multimodal interface capable of processing multilingual instructions provided through text, speech, or handwriting. This interface ensures the system to operate across diverse linguistic environments by unifying heterogenous inputs into a standardized text format before forwarding them to the cognitive layer.

For visual instruction acquisition, the system uses an onboard camera configured for AprilTag detection to provide precise spatial referencing and capture high-resolution images of a physical whiteboard. Text is extracted using docTR, an open-source OCR library (*40, 41, 54*). We selected docTR because it provides built-in support for Latin-script languages—including English, French, Spanish, German, Portuguese, and Italian—and can be custom-trained to recognize non-Latin writing systems, including Chinese, Japanese, Korean, and Cyrillic scripts. Additionally, we integrated the Canary-1B model (*52*) to process verbal instructions. Its speech-to-text (STT) handles voice commands in English, German, French, and Spanish.

Natural language requests from users were transformed into a series of workflow IDs by an LLM at the cognitive layer. To accommodate a wide range of user commands, the workflows were defined based on their semantic meaning rather than specific phrasing. The role of the LLM is strictly limited to identifying the user's intent and determining the optimal series of workflow IDs within a restricted list, rather than arbitrarily generating new robot behaviors. This design prevents LLM hallucinations and ensures control stability by operating the robot using only pre-defined workflows.

We selected the gemma4:31b model (*47*), which possesses extensive multilingual capabilities (Supplementary Table S3). To ensure real-time control stability, the AI processing unit (handling the gemma4:31b inference) is physically decoupled from the control unit, ensuring that computationally intensive cognitive processing does not interfere with the robot's physical actuation.

## Supplementary Materials

Results and Methods
Fig. S1
Tables S1 to S7
Movie S1: https://drive.google.com/file/d/1B17K-byf3GNa06bQ4TwYNjSr6ZCy-oqG/view?usp=drive_link
Movie S2: https://drive.google.com/file/d/1AItv2CJa0F3f82-eggh3bxfxDQhugSbZ/view?usp=sharing
Movie S3: https://drive.google.com/file/d/1YKhazD_f9KqC3ASecuiIDvqfI0Xnf4-B/view?usp=sharing
Movie S4: https://drive.google.com/file/d/1D1cBfKMQrrvrZX2ZUjbkxHodqMUj-K8T/view?usp=sharing
Movie S5: https://drive.google.com/file/d/1gLucVng7w1XUO8NWHMC_OUWJeKktootN/view?usp=sharing
Movie S6: https://drive.google.com/file/d/1HGd-bAGfuBtDOcLykf427R2LfSoG-TIH/view?usp=sharing

**Acknowledgments:** We thank Rajiv Murali, Sri Anandraj, Matthew Salaway, Sri Sankarapu, David Galassi, and Thomas Buchanan for their support and contributions to this study. **Funding:** This study was funded by the National Institute of Allergy and Infectious Diseases (NIAID) of the National Institutes of Health (NIH) grants R01AI095066 and R56AI095066. **Author contributions:** S.Y.P and H.L. conceived the study. H.L. acquired funding. S.Y.P. created the physical coding. S.Y.P., M.H., and A.N. developed the research methodology. S.Y.P., A.N., and H.L. conducted the investigation. H.L. coordinated project administration and provided research resources. S.Y.P. and M.H. contributed to software development and system implementation. S.Y.P. and H.L. performed system validation. S.Y.P. and H.L. conducted formal analysis. S.Y.P. and H.L. prepared the visualizations and drafted the original manuscript. S.Y.P., M.H., A.N., and H.L. reviewed and edited the manuscript. H.L. supervised the research. All authors reviewed and approved the final manuscript. **Competing interests:** Authors declare that they have no competing interests. **Data, code, and materials availability:** All codes developed in this study are available at Github (accessible at https://github.com/hayounlee-lab/MAUNA).

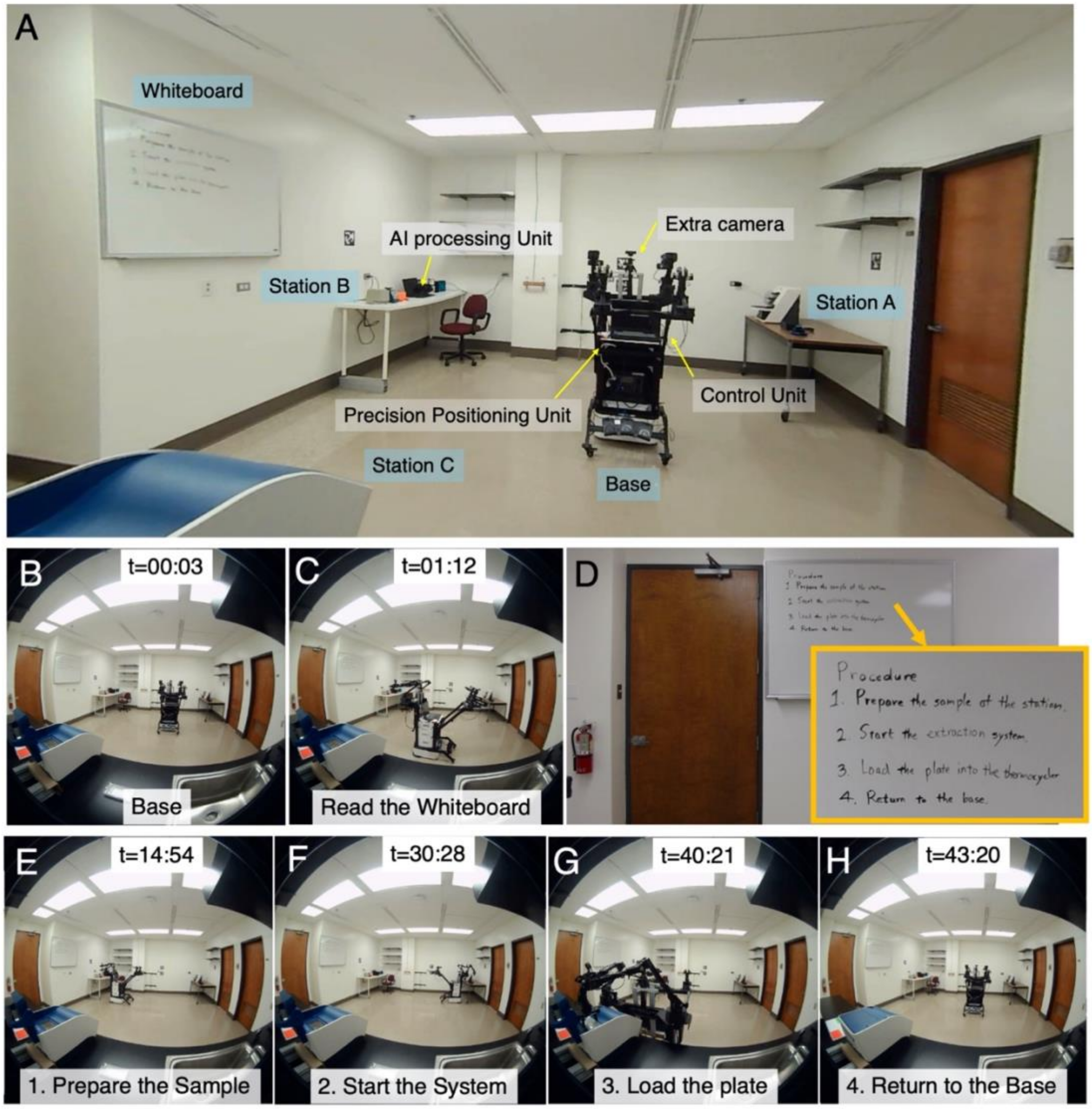

**Fig. 1. Demonstration of the physical coding framework for connecting fragmented islands of automation in a brownfield laboratory.** (**A**) System configuration of the robot and automation stations. MAUNA is built on a Mobile ALOHA-based control unit for real-time robot execution, a precision positioning unit (Raspberry Pi + AprilTag + extra camera) for real-time position feedback, and an AI processing unit (external GPU) for local multi-modal cognitive processing, all integrated via a multi-node ROS 2 architecture. Three tasks are designed across three stations to demonstrate the integration of isolated automation modules into a single cohesive workflow: (i) tube pick-up and vortexing (stand-alone manual sample preparation), (ii) system status verification and initiation via a button press, and (iii) microplate loading into a thermocycler. (**B-C**) Upon receiving the user’s initial command, MAUNA first navigates from its base to a physical whiteboard to read handwritten instructions, perceiving the highly abstract "physical code" on a physical object (**D**). It then sequentially performs tube pick-up and vortexing (**E**), system status verification and initiation (**F**), and microplate loading into a thermocycler (**G**), before returning to the base (**H**). The precise robot operations triggered by environmental perception confirm that our physical coding framework successfully unifies fragmented automation islands into a single, cohesive workflow (Supplementary Movie S1 and Supplementary Table S1).

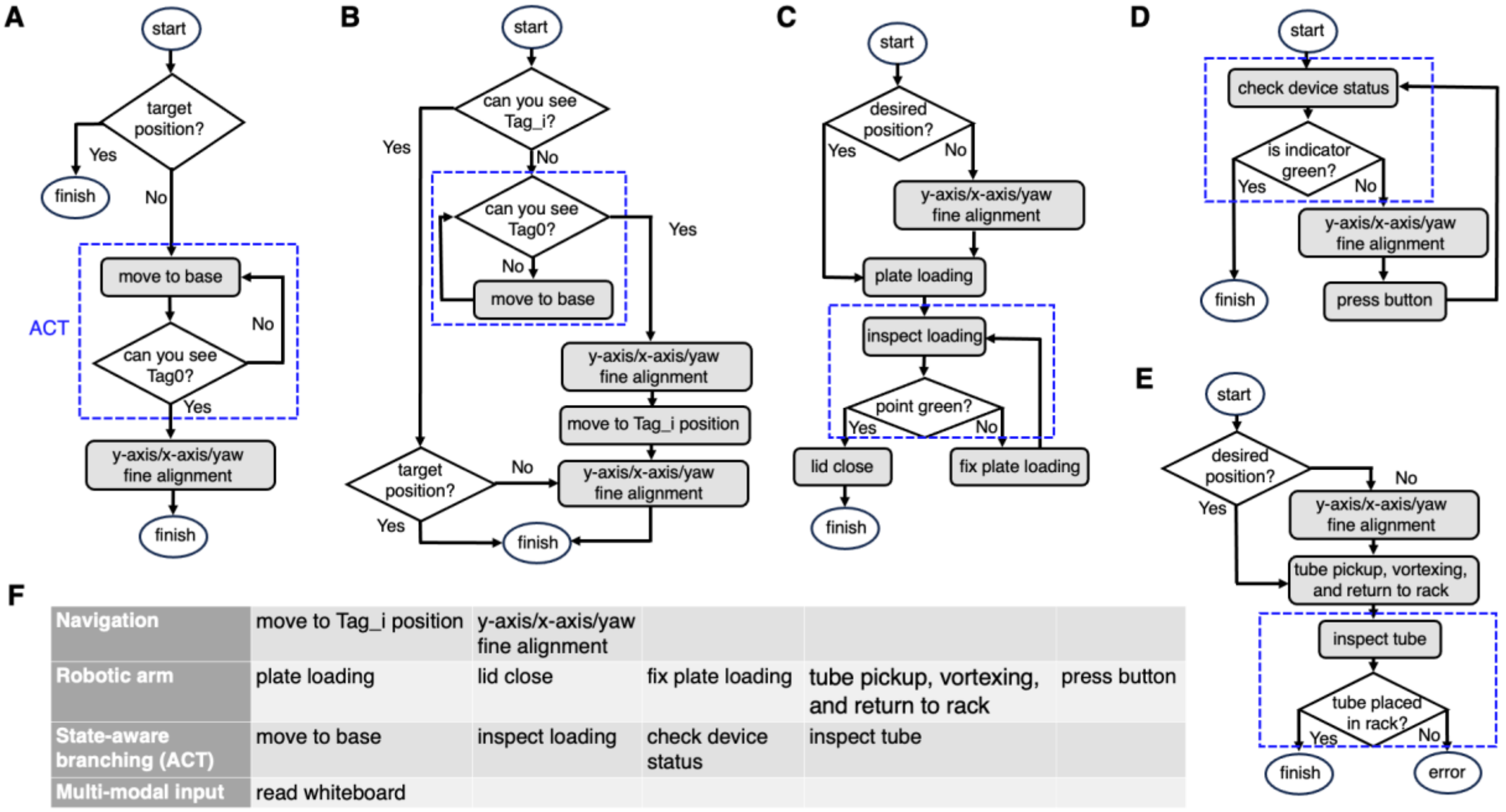

| | | | | | |
|---|---|---|---|---|---|
| **Navigation** | move to Tag_i position | y-axis/x-axis/yaw fine alignment | | | |
| **Robotic arm** | plate loading | lid close | fix plate loading | tube pickup, vortexing, and return to rack | press button |
| **State-aware branching (ACT)** | move to base | inspect loading | check device status | inspect tube | |
| **Multi-modal input** | read whiteboard | | | | |

**Fig. 2. Workflow construction from atomic tasks via action-based procedural programing.** **(A**) returning to the base, (**B**) moving to the designated station, (**C**) microplate loading at station C, (**D**) checking the device status and starting if necessary at station A, (**E**) vortexing the tube. (**F**) list of atomic tasks used in this work. Branching is performed based on the behavioral states generated by atomic task. Among these, the blue dashed lines indicate state-aware branching implemented using ACT. In particular, the transitions shown in (**C**) – (**E**) involve converting states observed from legacy devices into robot-interpretable states.

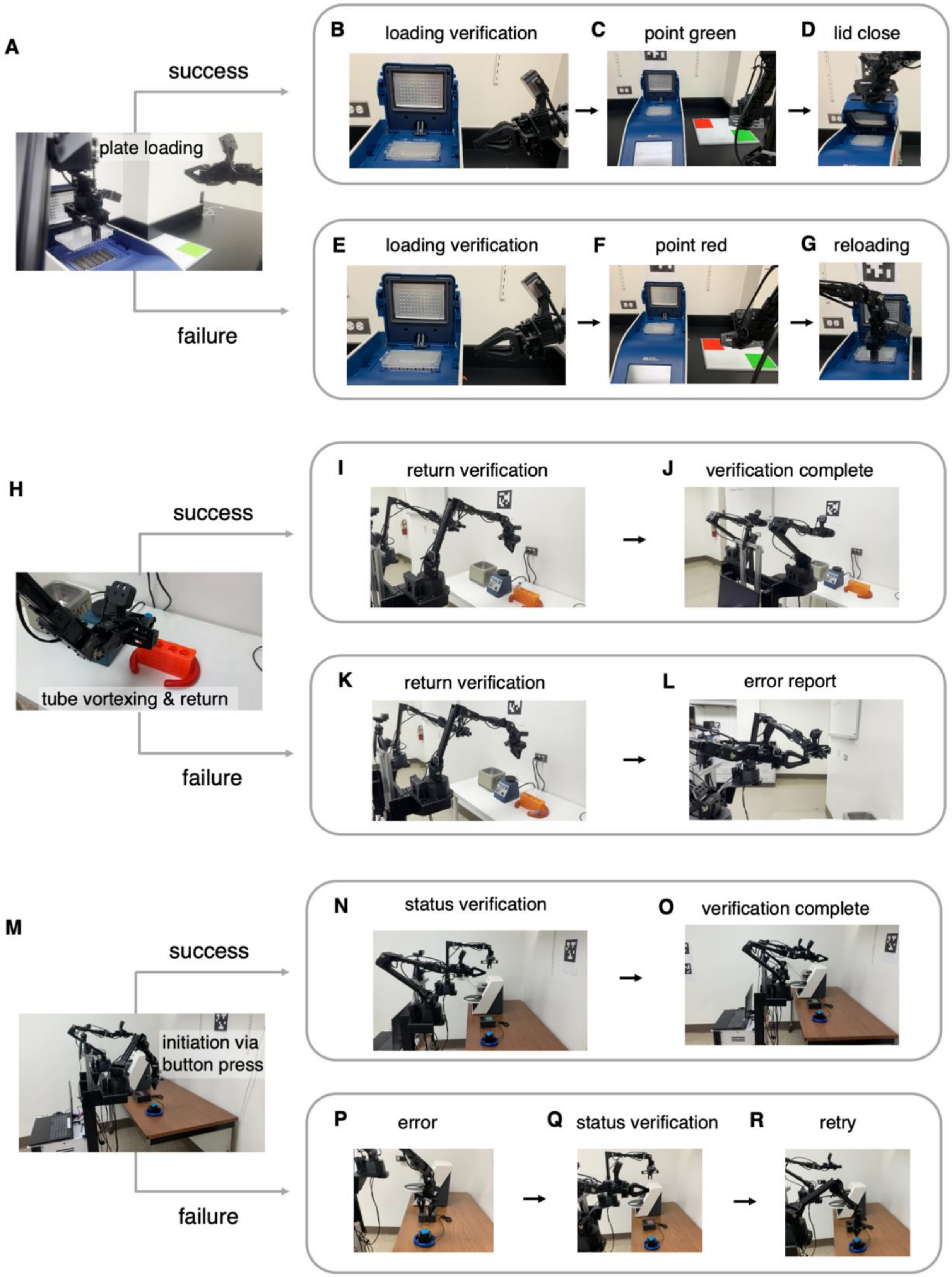

**Fig. 3. ACT-based branching for plate loading verification and correction.** **(A)** During plate loading, the microplate may be misplaced, necessitating a verification step and, if necessary, corrective reloading. To enable this, ACT is trained to generate distinct behavioral states

depending on the loading outcome, allowing the system to branch dynamically without hard-coded conditional logic. (**B**) Once plate loading is complete, a verification step is performed using the ACT policy. (**C**) In the successful case, where camera images confirm that the plate is correctly positioned, ACT generates a trajectory for the arm to point toward the green marker. The tactical layer reads this green behavioral state as a "success" signal and proceeds to execute the next atomic task—closing the lid (**D**)—thereby completing the plate loading operation. (**E**) In the failure case, cameras detect that the plate is misplaced, and (**F**) ACT generates a trajectory for the arm to point toward the red marker. (**G**) The tactical layer reads this behavioral state as an "error" signal, aborts the forward workflow, and triggers a corrective reloading task in which the left arm re-positions the plate. This ACT-driven branching ensures that the physical coding framework can autonomously detect and correct loading errors, maintaining robustness across the full workflow. **(H)** When returning the tube to the rack after vortexing, potential misplacement necessitates a verification step. **(I)** Verification via the ACT policy is performed once the tube return process is complete. **(J)** In the case of a successful return, ACT generates a trajectory for the arm to move to its ready position. The tactical layer interprets this pose as a “success” signal, finalizing the vortexing operation. **(K)** In the case of failure, cameras detect that the tube has been misplaced during the verification step. **(L)** The arm does not return to its ready position; the tactical layer interprets this behavioral state as an “error” signal, reporting the failure and canceling subsequent workflows. **(M)** In the button-press device initiation, the button may not be successfully actuated (e.g., if the gripper remains open due to an error), necessitating a verification step. **(N)** ACT-policy-based verification is performed immediately following the button-press attempt. **(O)** Upon success, the device indicator turns green, and ACT generates a trajectory for the arm to return to its ready position. The tactical layer interprets this pose as a “success” signal, completing the button-press initiation workflow. **(P)** In a failure scenario, such as when the gripper remains open and fails to press the button, **(Q)** MAUNA detects that the device indicator remains red during the verification step. **(R)** Following this failure verification, the arm moves back to its base position to initiate a fine-alignment process and a subsequent retry of the button press.

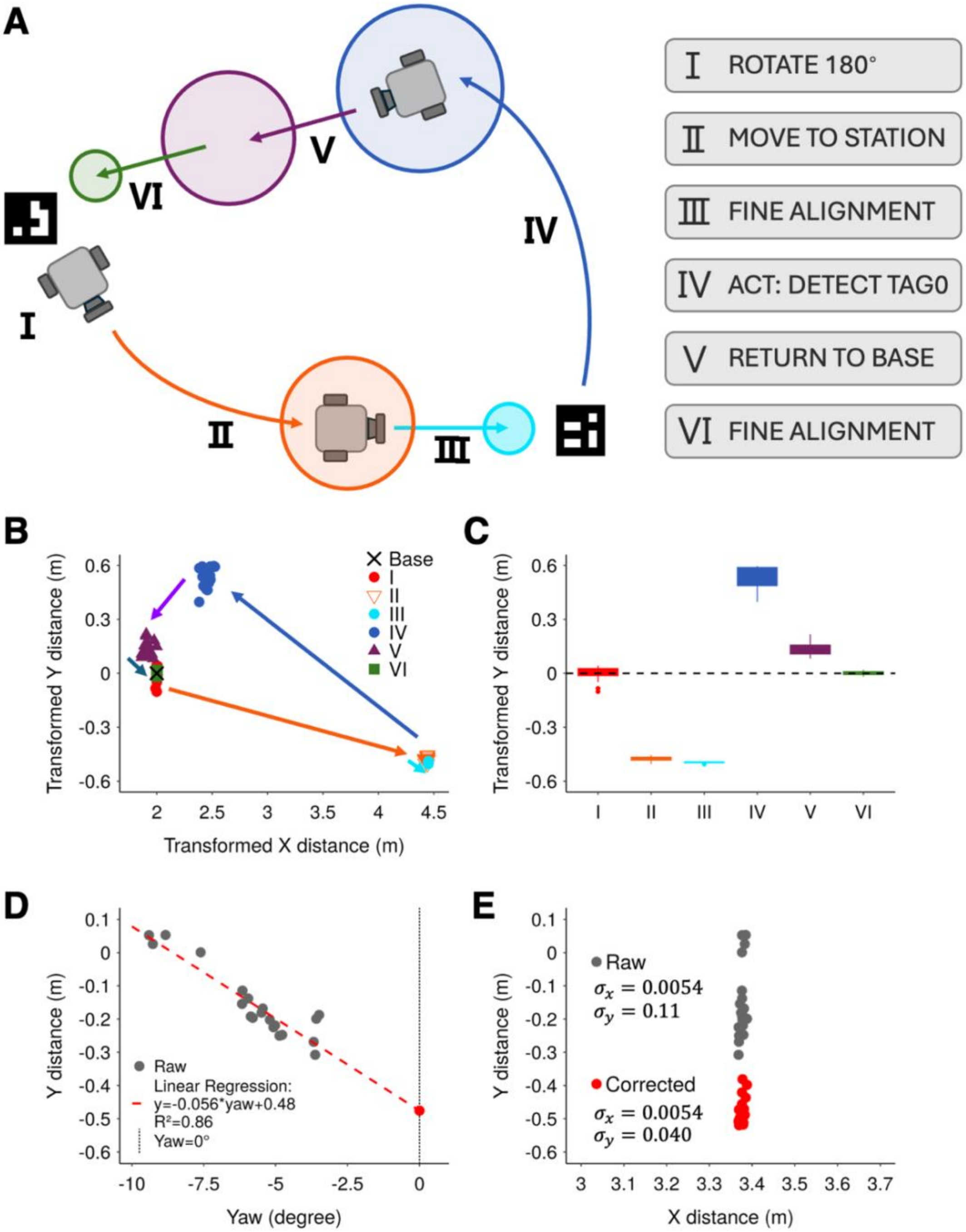

**Fig. 4. Precise mobile base positioning using odometry and AprilTag feedback.** (**A**) Schematic of the six-step cycle: (I) a 180° rotation via onboard odometry; (II) approach to the Station C using Tag1; (III) fine alignment with a tight positional tolerance to support precision tasks; (IV) ACT-based motion via onboard odometry to safely leave the station and search for Tag0; (V) return to the base using Tag0; and (VI) fine alignment using Tag0 to establish a consistent starting pose for the next cycle. (**B**) Robot positions at each stage across ten repetitions, plotted relative to Tag0 position. (**C**) Boxplot of the measured transformed $y$-distances relative to Tag0 at each stage (generated with geom_boxplot() in the R package ggplot2). (**D**) Correlation between yaw and the AprilTag-measured $y$-distance after the 180° rotation, showing a strong association ($R^2 = 0.86$). (**E**) Comparison of $x$- and $y$-distance variation after correcting the $y$-distance measurements for yaw dependence; corrected measurements still show greater variation in the $y$ direction than in the $x$ direction.

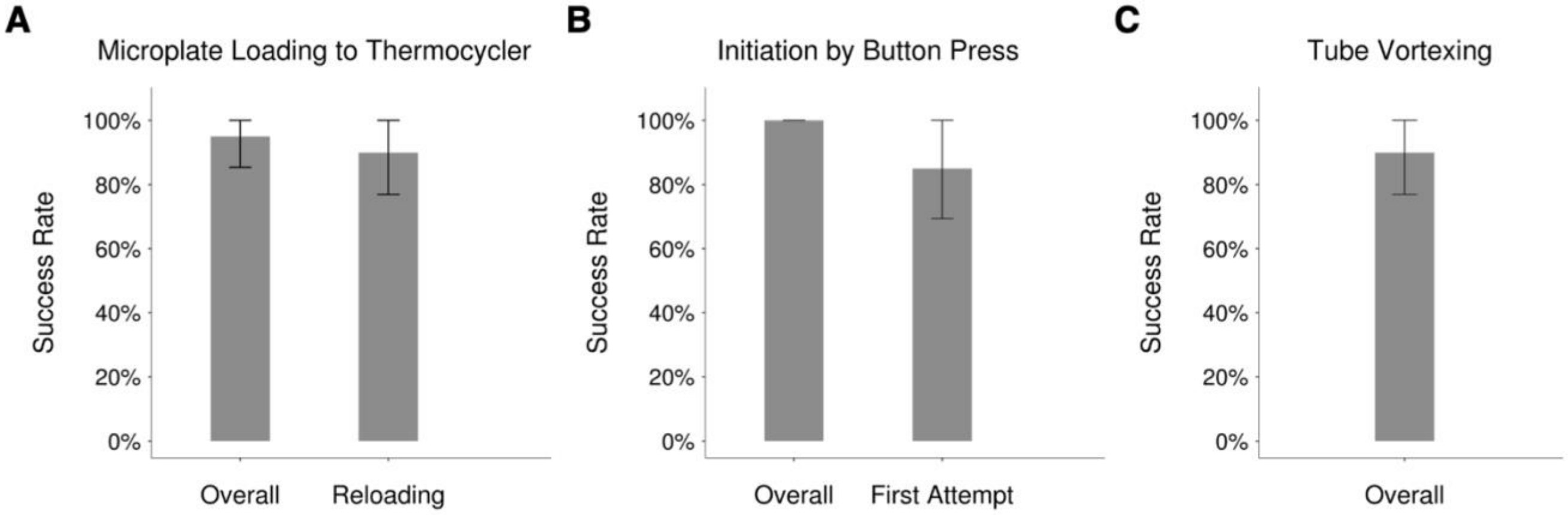

**Fig. 5. MAUNA’s execution success rates across three laboratory stations.** (**A**) MAUNA showed a 95% success rate [95% CI: 95.4% - 100%] in loading microplates into the thermocycler and closing the lid, with 19 of 20 trials succeeding on the first attempt. In a separate error-correction evaluation, MAUNA successfully reloaded intentionally misaligned plates in 18 out of 20 trials (90% success rate [95% CI: 76.9% - 100%]). (**B**) Successful initiation via button press was achieved in 100% of trials (20/20), with 17 trials successful on the first attempt and the remaining 3 succeeded upon re-alignment or gripper adjustment. (**C**) Tube handling and vortexing at Station B. The workflow consisting of tube pickup, vortexing, and return to rack achieved a 90% success rate [95% CI: 76.9% - 100%] (18/20 trials).

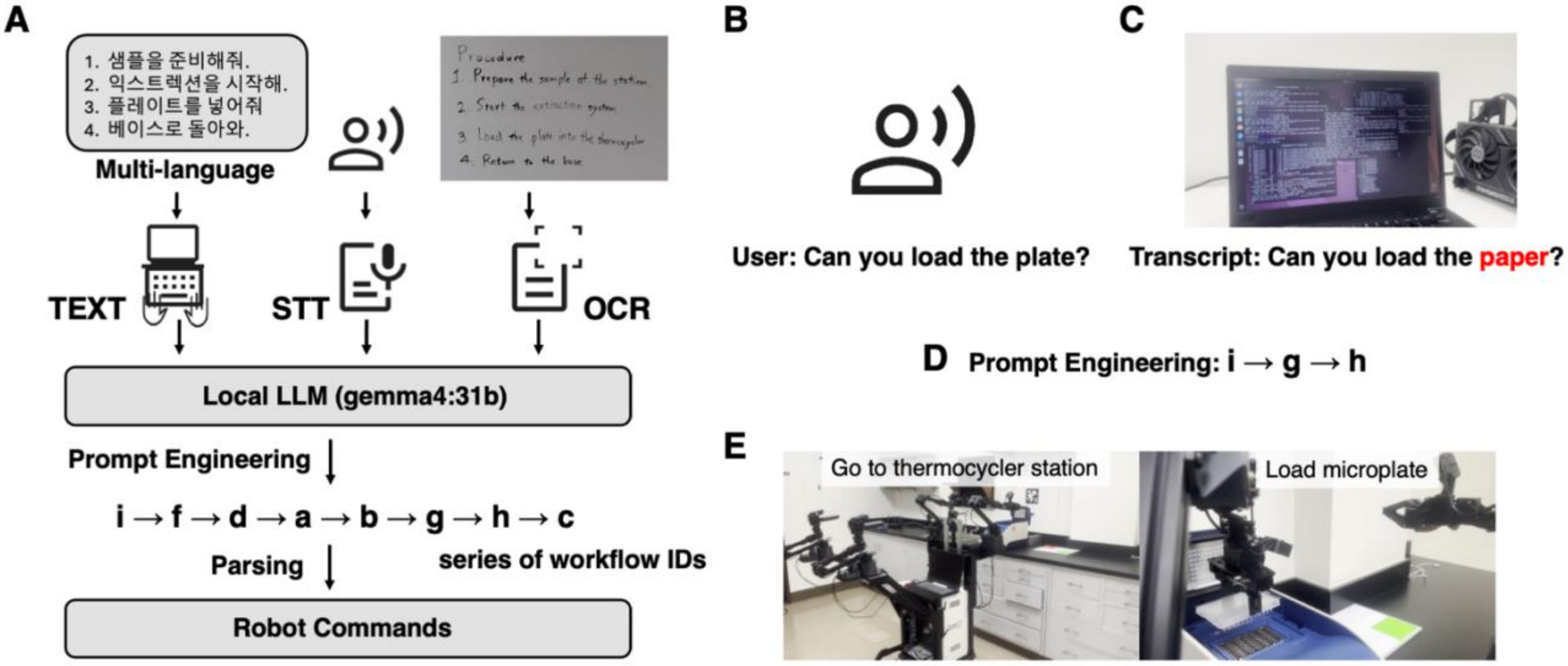

**Fig. 6. Multimodal input processing and task decomposition.** (**A**) Mauna processes multimodal inputs consisting of voice commands, handwritten text from a whiteboard, and multilingual text input. Voice commands are converted to text via a Speech-To-Text (STT) algorithm. Handwritten text is processed using Optical Character Recognition (OCR). The system supports multilingual text input, allowing MAUNA to interpret commands regardless of the language used. The resulting text is processed by a local open-source Large Language Model (LLM)—optimized through prompt engineering—to generate a sequence of tasks that are parsed into executable robot commands. In this example, the human command (“1. Prepare the sample of the station, 2. Start the extraction system, 3. Load the plate into the thermocycler, 4. Return to the base”) is mapped to the series of workflow IDs: **i → f → d → a → b → g → h → c** (where **i:** Initialize, **f**: Go to preparation station, **d**: Vortex tube at preparation station; **a**: Go to extraction station, **b**: Check device status and press if red, **g**: Go to thermocycler station, **h:** Load microplate into thermocycler, **c:** Go to base). (**B**) This task decomposition is highly robust. For example, assume the user says, "Can you load the plate?" (**C**) The STT system may misrecognize the utterance as "Can you load the paper?" (**D**) Through prompt engineering, such transcription errors do not impede the mapping process; the input is correctly resolved to the appropriate workflow sequence: **i** (Initialize) → **g** (Go to thermocycler station) → **h** (Load microplate into thermocycler). (**E**) Consequently, MAUNA successfully executes the intended workflow despite the transcription error.

# Supplementary Materials

## Title: Physical Coding for Brownfield Laboratory Automation with Multi-Modal Agentic Mobile AI Robot

**Authors:**

Sung Yong Park,[1] Minyu Huang[1,2], Atharva Naik[1,3], Hayoun Lee[1,*]

**Affiliations:**

[1]AI-Reinforce MedTech Program, Department of Immunology and Immune Therapeutics, Keck School of Medicine, University of Southern California, Los Angeles, United States

[2]Department of Computer Science, Viterbi School of Engineering, University of Southern California, Los Angeles, United States

[3]Applied Data Science Program, Viterbi School of Engineering, University of Southern California, Los Angeles, United States

*Corresponding author. Email: hayoun@usc.edu

# Results and Methods

## Table S1. MAUNA’s prompt and generated workflow ID sequence

| **MAUNA’s Prompt** |
| --- |
| The name of the location is as follows:<br>location A: DNA/RNA Extraction<br>location B: Robot Base<br>location C: Sample Station<br>location D: Thermocycler<br><br>There are several small tasks as follows:<br><br>a: Go to location A<br>b: Check the state of the switch at location A, and if it is red, press the switch<br>c: Go to location B<br>d: Vortex the tube at location C<br>e: Read whiteboard<br>f: Go to location C<br>g: Go to location D<br>h: Place the microplate into the thermocycler at location D<br>i: Initializing<br><br>Instructions:<br>1. Using the above small tasks, break down the user request below.<br>2. Starting point can be adjusted using "go to" tasks.<br>3. Show only the necessary result. Connect them with arrows "->".<br>4. Please start with initializing.<br><br>Now, process the following user request:<br><br>User Request:<br>1. Prepare the sample at the station.<br>2. Start the extraction system.<br>3. Load the plate into the thermocycler.<br>4. Return to the base. |
| **Workflow ID Sequence** |
| i -> f -> d -> a -> b -> g -> h -> c |

# Optimal LLM selection

Table S2 highlights the importance of selecting the right LLM. Gemma 4:31B, integrated into MAUMA, consistently produced correct workflow ID sequences.

**Table S2. Comparison of diverse LLMs in response to MAUNA’s prompt in Table S1**

| |
| --- |
| **gemma4:31b**<br>i -> f -> d -> a -> b -> g -> h -> c |
| **gpt-oss:20b**<br>Initializing -> Go to location C -> Vortex the tube at location C -> Go to location A -> Check the state of the switch at location A, and if it is red, press the switch -> Go to location D -> Place the microplate into the thermocycler at location D -> Go to location B |
| **solar:10.7b**<br>1. To prepare the sample, go to location C (f) and vortex the tube there.<br>2. To start the extraction system, go to location A (a), check if the switch is red (b), and if it is, press the switch.<br>3. To load the plate into the thermocycler, go to location D (g), place the microplate into the thermocycler (h), and initialize the thermocycler process (h -> i).<br>4. To return to the base, go to location B (c) after completing all necessary tasks. |
| **llama3:8b**<br>Here's the breakdown of the user request using the small tasks:<br><br>i -> a (Initializing -> Go to location A)<br>a -> b (Go to location A -> Check the state of the switch at location A, and if it is red, press the switch)<br>b -> c (Check the state of the switch at location A -> Go to location B)<br>c -> f (Go to location B -> Go to location C)<br>f -> d (Go to location C -> Vortex the tube at location C)<br>d -> e (Vortex the tube at location C -> Read whiteboard)<br>e -> f (Read whiteboard -> Go to location C)<br>f -> g (Go to location C -> Go to location D)<br>g -> h (Go to location D -> Place the microplate into the thermocycler at location D)<br>h -> c (Place the microplate into the thermocycler at location D -> Go to location B)<br>c -> i (Go to location B -> Initializing)<br><br>Note: Steps 1-3 are completed by the user request, and step 4 is to return to the base, which is not explicitly mentioned in the user request, but implied by the instruction to go back to the base. |
| **Gemma4:26b**<br>i -> f -> d -> a -> b -> g -> h -> c |
| **phi3:14b**<br>Initializing -> Go to location C -> Vortex the tube at location C (Prepare the sample at the station) -> Go to location A -> Check the state of the switch at location A, and if it is red, press the switch (Start the extraction system) -> Go to location D -> Place the microplate into the thermocycler at location D (Load the plate into the thermocycler) -> Go to location B |
| **Deepseek-r1:32b**<br>i (Initializing) -> a (Go to location A) -> b (Check the state of the switch at location A, and if it is red, press the switch) -> f (Go to location C) -> d (Vortex the tube at location C) -> g (Go to location D) -> h (Place the microplate into the thermocycler at location D) -> c (Go to location B) |
| **Gemini (no login, web version)**<br>i -> f -> d -> a -> b -> g -> h -> c |

**ChatGPT* (no login, web version)**

1. i->f->d->a->b->g->h->c
2. i -> e -> f -> d -> a -> b (if red, press switch) -> g -> h -> c
3. Initializing -> Go to location C -> Vortex the tube at location C -> Go to location A -> Check switch at location A (if red, press switch) -> Go to location D -> Place microplate into thermocycler at location D -> Go to location B

***ChatGPT generate various outcomes (see above three examples).

# Table S3. Verified multilingual user requests for MAUNA

| | |
| --- | --- |
| **1. Albanian**<br>· Përgatitni mostrën në stacion.<br>· Nisni sistemin e ekstraktimit.<br>· Vendosni pllakën në termocikler.<br>· Kthehuni në bazë. | **2. Latvian**<br>· Sagatavojiet paraugu stacijā.<br>· Sāciet ekstrakcijas sistēmu.<br>· Ievietojiet plati termociklerī.<br>· Atgriezieties bāzē. |
| **3. Arabic**<br>· قم بتحضير العينة في المحطة.<br>· ابدأ نظام الاستخلاص.<br>· ضع الصفيحة في جهاز دورة الحرارة (الثيرموسيكلر).<br>· عُد إلى القاعدة. | **4. Lithuanian**<br>· Paruoškite mėginį stotyje.<br>· Paleiskite ekstrakcijos sistemą.<br>· Įdėkite plokštelę į termociklerį.<br>· Grįžkite į bazę. |
| **5. Armenian**<br>· Պատրաստեք նմուշը կայանում:<br>· Գործարկեք արդյունահանման համակարգը:<br>· Տեղադրեք թիթեղը ջերմացիկլերի մեջ:<br>· Վերադարձեք բազա: | **6. Macedonian**<br>· Подгответе го примерокот на станицата.<br>· Стартувајте го системот за екстракција.<br>· Ставете ја плочката во термоциклерот.<br>· Вратете се во базата. |
| **7. Azerbaijani**<br>· Nümunəni stansiyada hazırlayın.<br>· Ekstraksiya sistemini işə salın.<br>· Planşeti termosiklerə daxil edin.<br>· Bazaya qayıdın. | **8. Malay**<br>· Sediakan sampel di stesen.<br>· Mulakan sistem pengekstrakan.<br>· Masukkan plat ke dalam termokitar.<br>· Kembali ke pangkalan. |
| **9. Bulgarian**<br>· Пригответе пробата на станцията.<br>· Стартирайте екстракционната система.<br>· Поставете плаката в термоциклера.<br>· Върнете се в базовата станция. | **10. Mongolian**<br>· Станц дээр дээж бэлтгэ.<br>· Экстракцийн системийг эхлүүл.<br>· Плитийг термоциклер руу хий.<br>· Суурь руу буцаж очино уу. |
| **11. Chinese Simplified**<br>· 在工位上准备好样本。<br>· 启动提取系统。<br>· 将板放入热循环仪中。<br>· 返回基地。 | **12. Norwegian**<br>· Klargjør prøven på stasjonen.<br>· Start ekstraksjonssystemet.<br>· Plasser platen i termosykleren.<br>· Gå tilbake til basen. |
| **13. Chinese Traditional**<br>· 在工作站準備樣本。<br>· 啟動萃取系統。<br>· 將盤片放入熱循環儀。<br>· 返回基地。 | **14. Persian**<br>· نمونه را در ایستگاه آماده کنید.<br>· سیستم استخراج را شروع کنید.<br>· پلیت را در ترموسایکلر قرار دهید.<br>· به پایگاه بازگردید. |
| **15. Croatian**<br>· Pripremite uzorak na stanici.<br>· Pokrenite sustav za ekstrakciju.<br>· Stavite pločicu u termocikler.<br>· Vratite se u bazu. | **16. Polish**<br>· Przygotuj próbkę na stacji.<br>· Uruchom system ekstrakcji.<br>· Włóż płytkę do termocyklera.<br>· Wróć do bazy. |
| **17. Czech**<br>· Připravte vzorek na stanici.<br>· Spusťte extrakční systém.<br>· Vložte destičku do termocykleru.<br>· Vraťte se na základnu. | **18. Portuguese**<br>· Prepare a amostra na estação.<br>· Inicie o sistema de extração.<br>· Carregue a placa no termociclador.<br>· Retorne à base. |
| **19. Danish**<br>· Forbered prøven på stationen.<br>· Start ekstraktionssystemet.<br>· Indlæg pladen i termocykleren. | **20. Romanian**<br>· Pregătiți proba la stație.<br>· Porniți sistemul de extracție.<br>· Introduceți placa în termociclor. |
| · Vend tilbage til basen. | · Reveniți la bază. |
| **21. Dutch**<br>· Bereid het monster voor bij het station.<br>· Start het extractiesysteem.<br>· Plaats de plaat in de thermocycler.<br>· Keer terug naar de basis. | **22. Russian**<br>· Подготовьте образец на станции.<br>· Запустите систему экстракции.<br>· Поместите планшет в термоциклер.<br>· Вернитесь на базу. |
| **23. Estonian**<br>· Valmistage proov jaamas ette.<br>· Käivitage ekstraktsioonisüsteem.<br>· Asetage plaat thermocyclerisse.<br>· Pöörduge tagasi baasi. | **24. Serbian**<br>· Pripremite uzorak na stanici.<br>· Pokrenite sistem za ekstrakciju.<br>· Stavite pločicu u termocikler.<br>· Vratite se u bazu. |
| **25. Finnish**<br>· Valmistele näyte asemalla.<br>· Käynnistä uuttojärjestelmä.<br>· Aseta levy lämpösyklaattoriin.<br>· Palaa tukikohtaan. | **26. Slovenian**<br>· Pripravite vzorec na postaji.<br>· Poženite sistem za ekstrakcijo.<br>· Vstavite ploščico v termocikler.<br>· Vrnite se v bazu. |
| **27. French**<br>· Préparez l'échantillon à la station.<br>· Démarrez le système d'extraction.<br>· Chargez la plaque dans le thermocycleur.<br>· Retournez à la base. | **28. Spanish**<br>· Prepara la muestra en la estación.<br>· Inicia el sistema de extracción.<br>· Carga la placa en el termociclador.<br>· Regresa a la base. |
| **29. Georgian**<br>· მოამზადეთ ნიმუში სადგურზე.<br>· ჩართეთ ექსტრაქციის სისტემა.<br>· ჩადეთ ფირფიტა თერმოციკლერში.<br>· დაბრუნდით ბაზაზე. | **30. Swahili**<br>· Tayarisha sampuli kituoni.<br>· Anzisha mfumo wa uchimbaji.<br>· Pakia sahani kwenye kifaa cha thermocycler.<br>· Rudi kwenye msingi. |
| **31. German**<br>· Bereiten Sie die Probe an der Station vor.<br>· Starten Sie das Extraktionssystem.<br>· Laden Sie die Platte in den Thermocycler.<br>· Kehren Sie zur Basis zurück. | **32. Swedish**<br>· Förbered provet vid stationen.<br>· Starta extraktionssystemet.<br>· Placera plattan i termocyklern.<br>· Återvänd till basen. |
| **33. Greek**<br>· Ετοιμάστε το δείγμα στον σταθμό.<br>· Ξεκινήστε το σύστημα εκχύλισης.<br>· Τοποθετήστε την πλάκα στον θερμοκυκλωτή.<br>· Επιστρέψτε στη βάση. | **34. Tagalog**<br>· Ihanda ang sampol sa istasyon.<br>· Simulan ang sistema ng ekstraksyon.<br>· Ilagay ang plato sa thermocycler.<br>· Bumalik sa base. |
| **35. Hindi**<br>· स्टेशन पर सैंपल तैयार करें।<br>· निष्कर्षण प्रणाली शुरू करें।<br>· थर्मोसाइक्लर में प्लेट लोड करें।<br>· बेस पर वापस जाएं। | **36. Thai**<br>· เตรียมตัวอย่างที่สถานี<br>· เริ่มระบบสกัด<br>· ใส่เพลทลงในเครื่องเทอร์โมไซเคลอร์<br>· กลับสู่ฐาน |
| **37. Hungarian**<br>· Készítse elő a mintát az állomáson.<br>· Indítsa el az extrakciós rendszert.<br>· Helyezze be a lemezt a termociklerbe.<br>· Térjen vissza a bázisra. | **38. Turkish**<br>· İstasyonda numuneyi hazırlayın.<br>· Ekstraksiyon sistemini başlatın.<br>· Plakayı termosiklere yerleştirin.<br>· Üsse geri dönün. |
| **39. Icelandic**<br>· Undirbúðu sýnið á stöðinni.<br>· Ræstu útdráttarkerfið.<br>· Settu plötuna í hitahringrásarvélina.<br>· Farðu aftur í bækistöðina. | **40. Ukrainian**<br>· Підготуйте зразок на станції.<br>· Запустіть систему екстракції.<br>· Помістіть планшет у термоциклер. |
| | · Поверніться на базу. |
| **41. Indonesian**<br>· Siapkan sampel di stasiun.<br>· Nyalakan sistem ekstraksi.<br>· Masukkan pelat ke dalam termosikler.<br>· Kembali ke pangkalan. | **42. Uzbek**<br>· Stansiyada namunani tayyorlang.<br>· Ekstraksiya tizimini ishga tushiring.<br>· Plitani termotsiklerga joylashtiring.<br>· Bazaga qayting. |
| **43. Italian**<br>· Prepara il campione alla stazione.<br>· Avvia il sistema di estrazione.<br>· Carica la piastra nel termociclatore.<br>· Torna alla base. | **44. Vietnamese**<br>· Chuẩn bị mẫu tại trạm.<br>· Khởi động hệ thống chiết xuất.<br>· Đặt đĩa vào máy luân nhiệt (thermocycler).<br>· Trở về căn cứ. |
| **45. Japanese**<br>· ステーションでサンプルを準備してください。<br>· 抽出システムを起動してください。<br>· サーマルサイクラーにプレートをセットしてください。<br>· ベースに戻ってください。 | **46. Zulu**<br>· Lungisa isampula esiteshini.<br>· Qala uhlelo lokukhipha.<br>· Layisha ipleti ku-thermocycler.<br>· Buyela esisekelweni. |
| **47. Kazakh**<br>· Станцияда үлгіні дайындаңыз.<br>· Экстракция жүйесін іске қосыңыз.<br>· Тақтаны термоциклерге салыңыз.<br>· Базаға оралыңыз. | |

# Table S4. Accurate workflow ID sequences generated by MAUNA upon various user requests

---

**User Request**

1. Prepare the sample by vortexing the tube at the sample station.
2. While you are there, read the whiteboard.
3. Go to the extraction system and start it if the switch is red.
4. Then go to the thermocycler and load the microplate.
5. Finish at the robot base.

**Workflow ID sequence**

i -> f -> d -> e -> a -> b -> g -> h -> c

---

**User Request**

1. Initialize first.
2. Prepare the sample at the sample station and read the whiteboard.
3. Go to the extraction system and start it by checking the switch and pressing it if it is red.
4. Once that is done, go to the thermocycler and load the microplate.
5. After loading the plate, return to the robot base.

**Workflow ID sequence**

i -> f -> d -> e -> a -> b -> g -> h -> c

---

**User Request**

1. Go to the sample station.
2. Vortex the tube.
3. Go to the DNA/RNA extraction area.
4. Check the switch and start the extraction if necessary.

**Workflow ID sequence**

i -> f -> d -> a -> b

---

**User Request**

1. Start the extraction system.
2. Load the microplate into the thermocycler.
3. Return to the robot base.

**Workflow ID sequence**

i -> a -> b -> g -> h -> c

---

**User Request**

1. Prepare the tube at the sample station.
2. Load the plate into the thermocycler.
3. Go back to the base.

**Workflow ID sequence**

i -> f -> d -> g -> h -> c

---

**User Request**

1. Go to the DNA/RNA extraction area and start the system.
2. Return to the robot base.

**Workflow ID sequence**

i -> a -> b -> c

---

**User Request**

1. Go to the DNA/RNA extraction area.
2. Return to the robot base.

**Workflow ID sequence**

i -> a -> c

---

**User Request**

1. Prepare the sample.

---

---

2. Start the extraction.
3. Put the plate into the thermocycler.
4. Return to base.

**Workflow ID sequence**

i -> f -> d -> a -> b -> g -> h -> c

---

**User Request**

1. Vortex the tube at the station.
2. Start the extraction system.
3. Load the plate into the thermocycler.

**Workflow ID sequence**

i -> f -> d -> a -> b -> g -> h

---

**User Request**

1. Go to the extraction area.
2. If the switch is red, press it.
3. Go to the thermocycler.
4. Return to the base.

**Workflow ID sequence**

i -> a -> b -> g -> c

---

**User Request**

1. Read the whiteboard.
2. Prepare the sample at the station.
3. Start the extraction system.
4. Load the microplate into the thermocycler.
5. Return to the base.

**Workflow ID sequence**

i -> e -> f -> d -> a -> b -> g -> h -> c

---

# Table S5. MAUNA’s workflow ID decomposition upon various mixed-language user requests

---

**User Request (English + Korean)**

1. Go to the sample station. 샘플을 vortex 해주세요.
2. Start the extraction system.
3. Thermocycler 에 plate 를 넣어주세요.
4. Return to the base.

**Workflow ID sequence**

i -> f -> d -> e -> a -> b -> g -> h -> c

---

**User Request (English + Japanese)**

1. DNA/RNA extraction 위치로 이동하세요.
2. Check the switch and start the system if needed.
3. プレートを thermocycler に入れてください。
4. Go back to the robot base.

**Workflow ID sequence**

i → a → b → g → h → c

---

**User Request (English + Chinese)**

1. Prepare the sample at the station.
2. 请在 Sample Station 涡旋管子。
3. Start the extraction system.
4. 将 microplate 放入 thermocycler。
5. Return to base.

**Workflow ID sequence**

i → f → d → a → b → g → h → c

---

**User Request (Korean + English + Japanese)**

1. Sample Station 으로 가서 tube 를 vortex 하세요.
2. DNA/RNA extraction 으로 이동하고 extraction 을 시작하세요.
3. Thermocycler 에 microplate を入れてください.
4. Robot Base 로 돌아가세요.

**Workflow ID sequence**

i → f → d → a → b → g → h → c

---

**User Request (English + Spanish + Korean)**

1. Go to location C. 준비가 되면 tube 를 vortex 하세요.
2. Ve a la ubicación A y start the extraction system.
3. Coloca la microplate en el thermocycler.
4. Robot Base 로 돌아가세요.

**Workflow ID sequence**

i → f → d → a → b → g → h → c

---

## Code bootstrapping

Workflow scripts used in the tactical layer can also be easily coded using an LLM, based on the predefined usage instructions for the atomic tasks. This can be easily achieved simply by writing a straightforward prompt, without using any commercial services. Furthermore, an LLM can also be used to improve the effectiveness of writing these simple prompts. This is analogous to the process of initially writing a C compiler in another language and then improving it using the compiler that was subsequently developed. For example, when writing a Bash script that uses the atomic tasks defined herein to reach the extraction station, entering the following prompt into gemma4:31b produces the desired result (Table S6). These results demonstrate that fully functional workflows can be created using only the descriptions of the scripts used in the execution layer. This shows that, by adopting this separation of concerns, it is possible to achieve a safe design in which the LLM is completely isolated from the actual input/output (I/O) operations.

**Table S6. LLM-generated workflow from prompt for code bootstrapping**

| Prompt used |
| --- |
| Suppose the following atomic tasks are defined and stored in ~/mauna_operation/atomic_tasks. (Make sure to explicitly specify bash when executing them.)<br>check_device_status.bash: Checks the status of the extraction machine. It works when the device has reached at least a rough position near Tag 2.<br>inspect_tube.bash: Checks whether the tube has been properly inserted after vortexing. It operates at position 3f.<br>fine_alignment.bash: Adjusts the position. Rough positions are 1, 2, and 3, while precise positions are 1f, 2f, and 3f. It is used as follows: fine_alignment.bash 1f.<br>inspect_loading.bash: Checks whether the plate has been loaded properly. It operates at position 1f.<br>move_to_base.bash: Moves the device to a position near the base where Tag 0 is visible.<br>Check whether Tag 0 is visible. If it is not visible, execute this script multiple times. Eventually, Tag 0 should be found.<br>To ensure reliability, perform a check to see whether Tag 0 is visible, and then repeat the procedure as necessary.<br>Once Tag 0 becomes visible, execute fine_alignment to adjust the position precisely.<br>Position 0 is the default position, while 0n is an effective position when moving toward Tag 2.<br>Even when passing through the base, fine_alignment must always be executed to ensure that the positioning is accurate.<br>plate_loading.bash: Loads the plate. It operates when the device reaches position 1f.<br>read_whiteboard.bash: Reads the whiteboard and executes the instructions written on it. It operates at position 1b.<br>vortexing.bash: Performs vortexing. It operates at position 2f.<br>close_lid.bash: Closes the thermocycler lid. It operates at position 1f.<br>fix_plate_loading.bash: Attempts to fix an incorrectly positioned plate. It operates at position 1f.<br>move_to_tag.bash: Moves the device from the base to a position where each respective tag is visible. It accepts arguments 1, 2, and 3.<br>These positions are not yet the actual stations; the device only moves to their vicinity.<br>To reach the actual station, fine_alignment.bash must be executed roughly afterward.<br>press_button.bash: Presses a button. |

verify_behavioral_state.bash: Verifies each behavioral state.
The predefined values for the --custom argument are base, tag_0, tag_1, tag_2, tag_3, plate, tube, and button.
base: Checks whether the device has reached the base position.
tag_0, tag_1, tag_2, and tag_3: Check whether each corresponding tag is visible.
tag_1: The thermocycler station.
tag_2: The extraction station.
tag_3: The sample station.
Now, suppose we want to create a workflow that brings the device to the vicinity of the extraction station.
Since precise alignment takes time, we will create a separate workflow for actually operating the equipment. Therefore, this workflow should only focus on reaching the vicinity of the extraction station.
Please create a simple Bash script that handles the following two cases separately:
When the device is currently at another location.
When the device is already at the desired location.
In the case where the device is at another location, it should be possible to reach the extraction station via the base.
Integrate the case where the device is already at the extraction station and the case where it is at another location into a single script.

**Generated workflow by LLM (gemma4:31b)**

```bash
#!/bin/bash

# Directory where atomic tasks are stored
TASK_DIR="$HOME/mauna_operation"

echo "Checking if the device is already in the vicinity of the extraction station..."

# Case 1: Check if the device is already at the desired location (Tag 2)
if bash "$TASK_DIR/verify_behavioral_state.bash" --custom tag_2; then
    echo "Device is already at the extraction station vicinity. No movement required."
else
    echo "Device is at another location. Initiating movement via the base..."

    # Case 2: Device is at another location.
    # Step A: Move to the base and ensure Tag 0 is visible.
    # The prompt specifies to execute move_to_base multiple times until Tag 0 is found.
    until bash "$TASK_DIR/verify_behavioral_state.bash" --custom tag_0; do
        echo "Tag 0 not visible. Executing move_to_base..."
        bash "$TASK_DIR/move_to_base.bash"
    done
    echo "Tag 0 is now visible."

    # Step B: Move from the base to the vicinity of the extraction station (Tag 2).
    echo "Moving from base to the vicinity of Tag 2..."
    bash "$TASK_DIR/move_to_tag.bash" 2

    # Final verification to ensure the device reached the vicinity
    if bash "$TASK_DIR/verify_behavioral_state.bash" --custom tag_2; then
        echo "Successfully reached the vicinity of the extraction station."
```

```
    else
      echo "Error: Failed to reach the vicinity of the extraction station."
      exit 1
    fi
  fi
```

## Challenges in ACT and VLM

For the atomic task of inspecting tube, we trained an ACT to verify whether a tube was correctly inserted vertically into a rack. We found that using the original full-frame camera images hindered accurate judgment due to the presence of excessive visual features (Fig. S1A). This issue was resolved by cropping and zooming in on the relevant portion of the image during recording and using these zoomed-in images for training (Fig. S1B). Similarly, when employing a VLM such as gemma4:31b to assess the status of the tube in the image below, there are instances where the model fails to produce accurate results (Table S7).

For the atomic task of tube inspection, we trained an ACT to verify whether a tube was correctly inserted vertically into a rack. We observed that using original full-frame camera images hindered accuracy due to excessive visual noise (Fig. S1A). This was resolved by cropping and zooming in on the target region during recording, and subsequently using these focused images for training (Fig. S1B). Similarly, when employing a VLM such as gemma 4:31b to assess the tube status based on the input image, VLM occasionally failed to produce accurate results (Table S7).

**A**

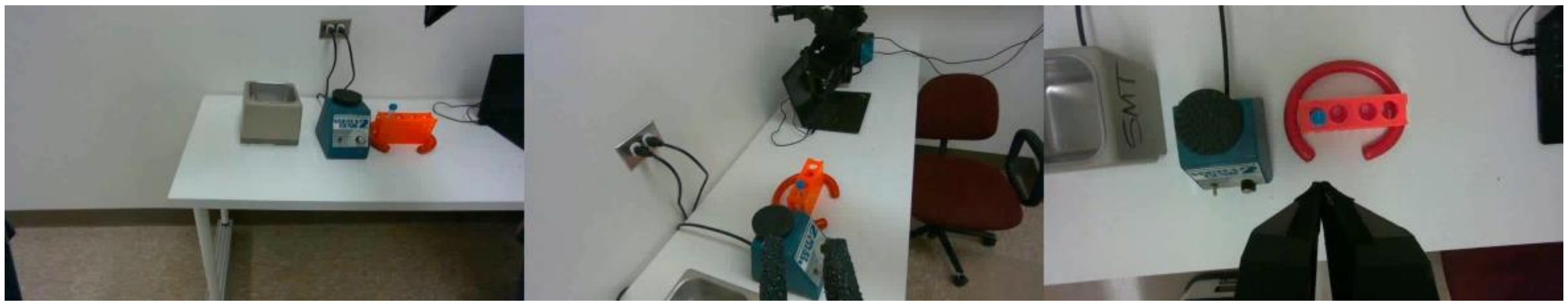

**B**

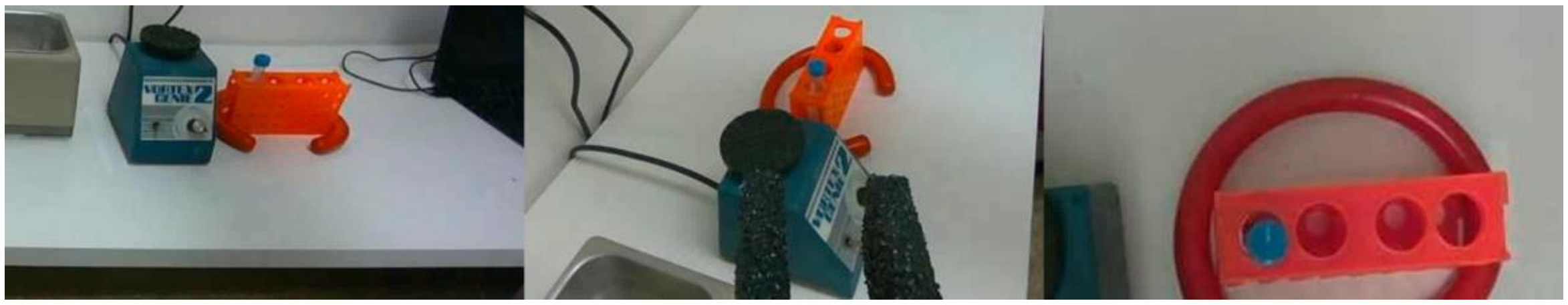

**Fig. S1. Full frame camera images (A) and cropped images (B).**

**Table S7. Both correct and incorrect answers generated by VLM**

---

**Image**

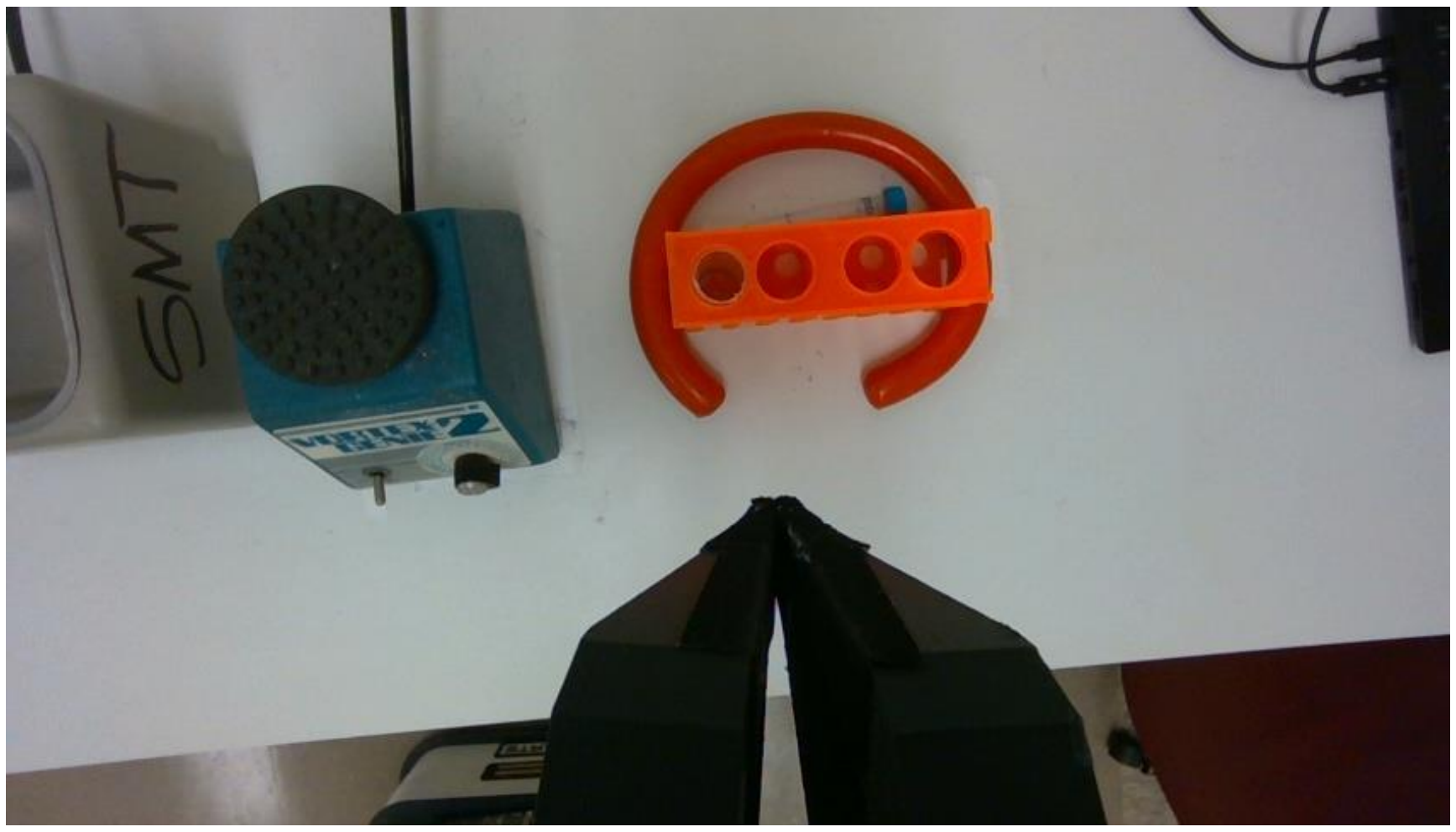

**Prompt**

Please describe the image. Is there a tube with a light blue cap inside the rectangular rack in the middle? Thin tubes that are part of the holder should be excluded. If such a tube is present, please describe its condition.

**Incorrect Answer**

The image shows a white tabletop with several objects on it. On the left, there is a white device with "SMT" printed on it, and next to it is a blue device with a black, textured circular top. In the center is an orange plastic holder consisting of a circular outer ring and a rectangular inner rack with several holes. At the bottom of the frame is a black, V-shaped object.

Yes, there is a tube with a light blue cap located in the rectangular rack in the middle. It is positioned vertically in the third hole from the left. The tube has a clear plastic body and a light blue cap, and it appears to be in good, intact condition.

---

**Image**

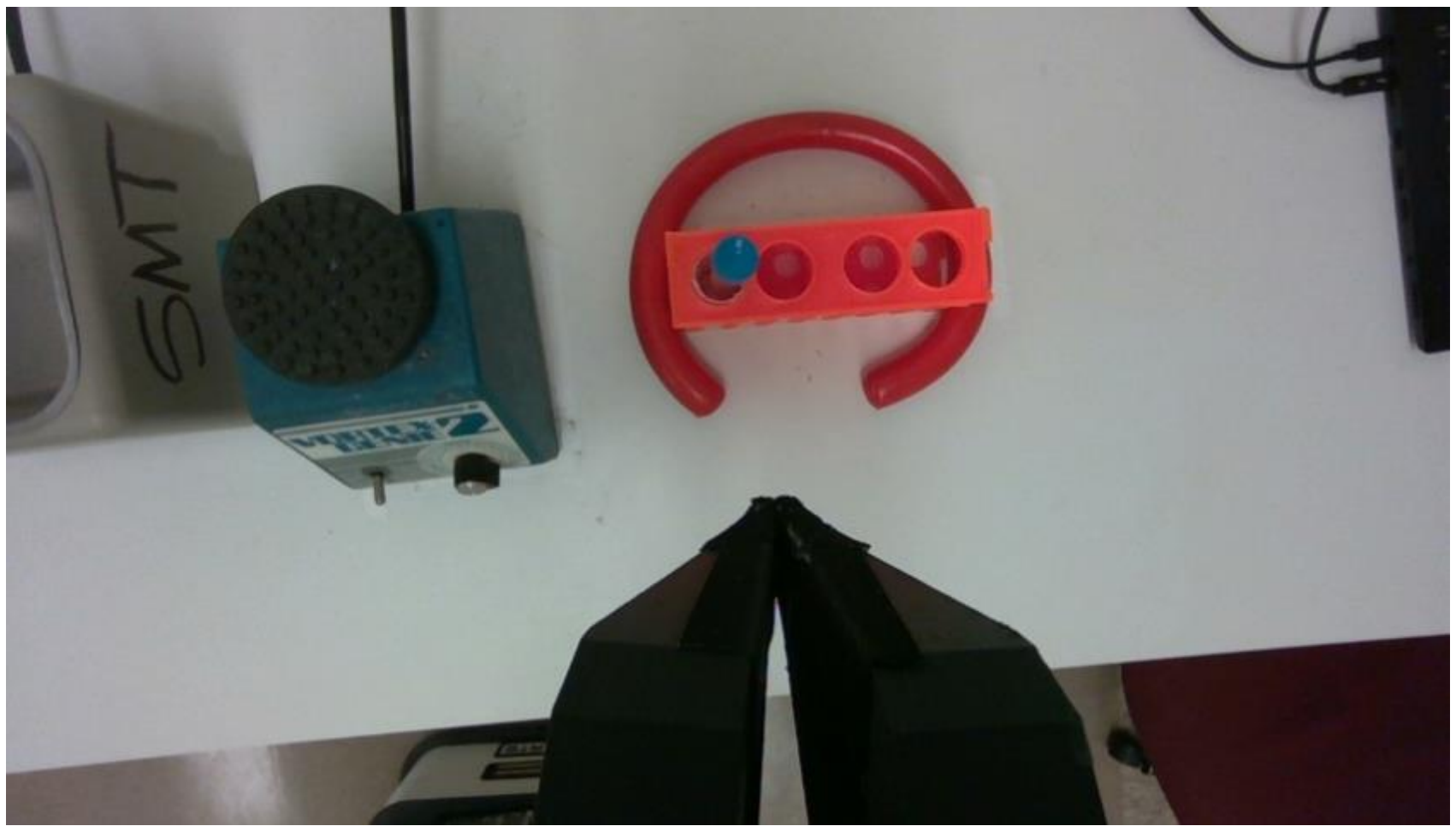

**Prompt**

Please describe the image. Is there a tube with a light blue cap inside the rectangular rack in the middle? Thin tubes that are part of the holder should be excluded. If such a tube is present, please describe its condition.

**Correct Answer**
The image shows a top-down view of several items on a white surface. On the left is a piece of light grey equipment with "SMT" printed on it, next to a blue rectangular device with a black, textured circular grip on top. In the center, there is a large red circular ring, and inside that ring sits a small, rectangular orange rack. At the bottom of the frame, the black jaws of a clamp or vice are visible. A black cable and part of a black electronic device are on the right.

Yes, there is a tube with a light blue cap located in the leftmost hole of the orange rectangular rack. The tube is sitting upright, and the cap appears to be intact and securely closed.

---

## Rationale for OCR system

Extracting text directly via an LLM can result in the generation of unintended commands, such as the misidentification of characters as an unrelated foreign language. To mitigate these errors, we implemented a dedicated, task-specific OCR pipeline to ensure that only the target text is processed.

## Physical coding’s architectural basis for safe execution

Our proposed three-layer architecture provides a robust framework for the explicit separation of execution authority within agentic AI systems. The fundamental distinction between this approach and general-purpose computer-use architectures lies not merely in the degree of access restriction, but in the separation of task requests from execution authority. In general-purpose computer-use architectures, LLMs directly generate low-level GUI actions which are subsequently executed through a general-purpose control interface. By contrast, our architecture treats LLM outputs as requests for predefined tasks, whose execution procedures and operational boundaries are independently specified at the execution layer. The cognitive layer interprets user instructions and generates task requests, while the tactical layer organizes these requests into workflows composed of predefined tasks. The execution layer then performs these tasks through explicitly implemented procedures, without granting the LLM direct access to low-level control interfaces. Consequently, the LLM cannot expand its executable action space simply by generating new commands. Furthermore, because the operational scope and expected outcomes of individual tasks can be specified in advance, their execution can be systematically verified, and potential failures can be addressed through explicit modifications to task implementations and execution constraints. This separation enables more predictable and controllable system behavior by establishing execution authority as a property of the system architecture rather than of the LLM’s output.

## Left-arm gripper modification

The standard Mobile ALOHA gripper has a maximum opening width insufficient for the accommodation of standard 96-well microplates, redering direct manipulation infeasible. To overcome this limitation, we modified the gripper to extend its grasping span, prioritizing reliable microplate handling over fine manipulation dexterity.

Specifically, we obtained the “013.stl” component from the open-source Adaptive Robot Gripper EBG-20 design available on Thingiverse (https://www.thingiverse.com/thing:6460227). This part was fabricated in-house using a Prusa MK4 3D printer (Prusa Research, Czech Republic) with genuine Prusament PETG filament, employing the default PrusaSlicer printing profile. The fabricated component was mounted onto the gripper assembly of the Mobile ALOHA left arm. Addtionally, anti-slip tape was applied to the gripping surfaces to enhance friction and improve grasp stability during microplate transportation and manipulation.